\documentclass[11pt]{article}

\usepackage[final]{acl}

\usepackage{times}
\usepackage{latexsym}
\usepackage{amsmath}
\usepackage{bm}
\usepackage{booktabs}  
\usepackage{multirow}
\usepackage{amssymb}
\usepackage{bbding}
\usepackage{subcaption}
\usepackage{xcolor}
\usepackage{colortbl}
\usepackage{verbatim}

\usepackage[T1]{fontenc}

\usepackage[utf8]{inputenc}

\usepackage{microtype}

\usepackage{inconsolata}

\usepackage{graphicx}

\title{DyBenchEval: A Comprehensive Evaluation Suite for Measuring LLM-as-Dynamic-Benchmarker}

\author{Pei Ke$^{1,2}$, Jingye Wang$^1$, Maolin Sun$^1$, Lan Wang$^1$, Haitao Peng$^1$, Bosi Wen$^3$, \\
\textbf{Enping Hu$^1$, Ruyi Luo$^1$, Minlie Huang$^3$, Ke Qin$^{1,2,}$\thanks{ Corresponding author}} \\
$^{1}$Laboratory of Intelligent Collaborative Computing, \\ University of Electronic Science and Technology of China, Chengdu, China \\
$^{2}$Ubiquitous Intelligence and Trusted Services Key Laboratory of Sichuan Province \\
$^{3}$The Conversational Artificial Intelligence (CoAI) Group, Tsinghua University\\
\tt\small kepei@uestc.edu.cn, 202522900230@std.uestc.edu.cn, qinke@uestc.edu.cn}

\begin{document}
\maketitle
\begin{abstract}

Dynamic benchmarking is an essential research direction in the evaluation of large language models (LLMs) to avoid data contamination. Although existing works have proposed LLM-based methods for dynamic benchmarking, a unified paradigm for performance comparison among different LLMs remains lacking, which hinders researchers from model selection for specific domains and tasks. To address this challenge, we propose a comprehensive evaluation suite called DyBenchEval, including a novel seed dataset across 4 domains and 7 tasks as well as multi-aspect evaluation metrics. A cross data filling method is utilized for high-quality data augmentation with domain/task-level similarity, aiming to overcome the data scarcity problem. For automatic metrics, we consider coherence, correctness, and diversity of LLM-generated evaluation samples, simultaneously measuring the respective quality of generated questions / answers and the relationship between them. Extensive experimental results on DyBenchEval reveal deficiencies in 11 mainstream closed-source and open-source LLMs when dealing with dynamic benchmarking across different domains and tasks.

\end{abstract}

\section{Introduction}

With rapid development of large language models (LLMs), they have achieved remarkable performance across various natural language processing (NLP) tasks, including open-domain question answering \cite{yang2025qwen3}, mathematical reasoning \cite{shao2025deepseekmathv2}, and code generation \cite{zhu2024deepseekcoderv2}. Thereby, how to effectively benchmark LLMs' capacities in different tasks becomes a key research focus and attracts much attention \cite{chang2024llmevalsurvey}. High-quality benchmarking datasets are expected to reflect LLMs' performance accurately, guide the selection of LLMs for specific tasks, and reveal LLMs' deficiencies for future improvement \cite{ahuja2023mega,wang2025selfevolving}.

Although there are already numerous benchmark datasets for evaluating LLMs' performance, these static datasets are increasingly inadequate for a thorough and precise assessment of LLMs \cite{zhu2024dyval} due to the potential data contamination issues \cite{dong2024contamination,chen2025dybenchsurvey}. Since there is a pressing demand for data use in the persistent improvement of LLMs, public benchmark datasets may be improperly included during the training process, leading to unreliable evaluation results \cite{wang2025selfevolving}. To address this limitation, a line of work on \textit{LLM-as-Dynamic-Benchmarker} has emerged recently, which dynamically generates evaluation samples instead of using a fixed set of data and thus provides contamination-free benchmarking \cite{chen2025dycodeeval}. These works employ LLM-based methods to update existing benchmark datasets and acquire diversity- and complexity-controlled new samples \cite{bai2023examiner,cheng2024autodetect,chen2025dycodeeval}.

\begin{figure}[!t]
    \centering
\includegraphics[width=1.0\linewidth]{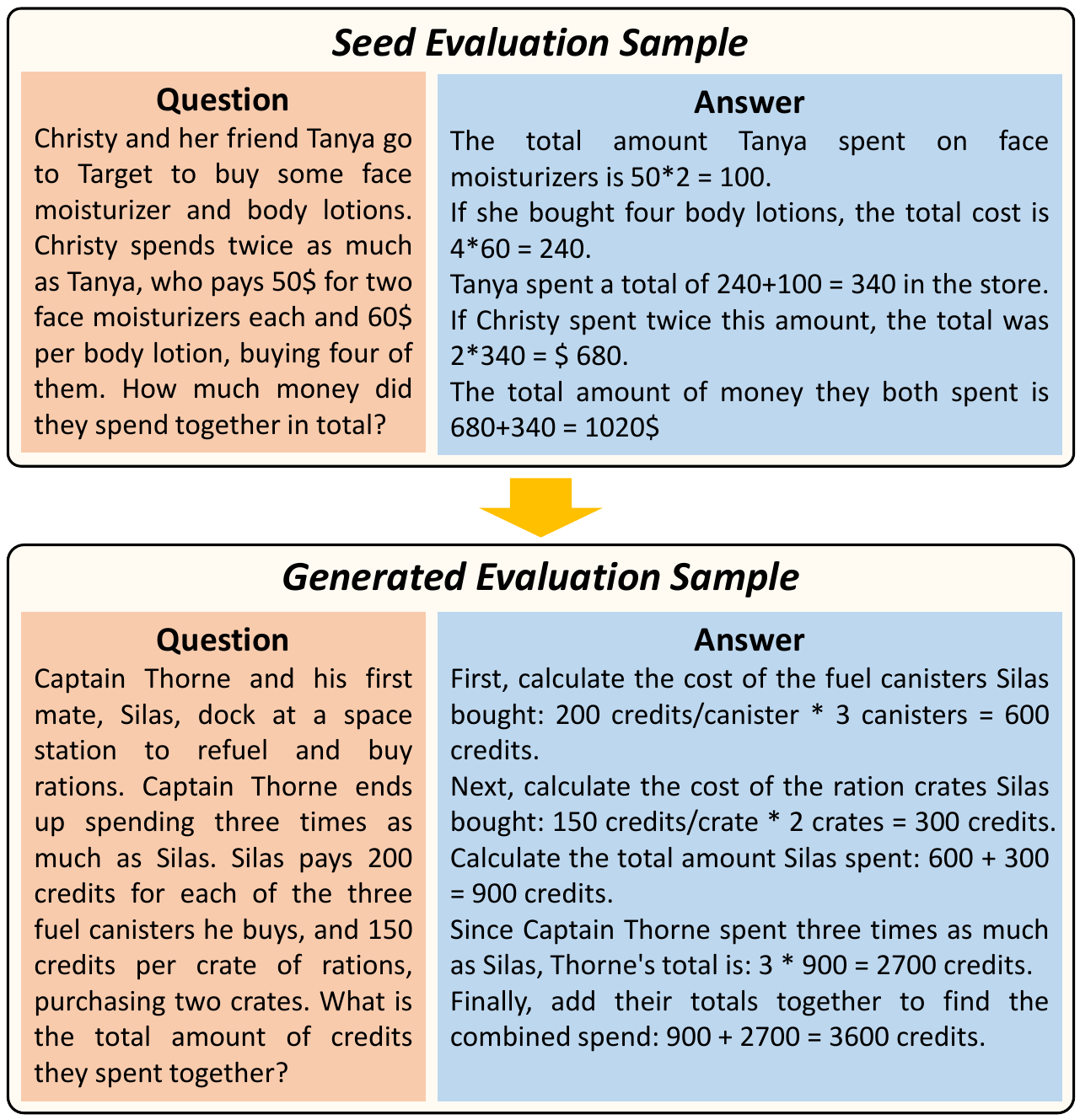}
    \caption{Illustration of dynamic benchmarking, aiming to generate new evaluation samples from seed ones.}
    \label{fig:intro}
\end{figure}

However, a unified evaluation paradigm for comparing the performance of different LLMs in terms of dynamic benchmarking remains lacking. This hinders researchers from effectively selecting the most suitable one when they tend to dynamically update benchmark datasets for specific domains and tasks.
Most of the existing works focus on restricted domains / tasks such as reasoning \cite{zhu2024dyval,wang2025selfevolving} and code generation \cite{chen2024ppm,chen2025dycodeeval,jain2025livecodebench}, and adopt task-specific seed datasets and metrics for automatic judgments. This evaluation paradigm limits the application scenarios of these methods and ignores the comparison with potentially similar baselines, leading to missing consensus on the performance ranking of LLMs for dynamic benchmarking across various domains and tasks.


To address this issue, we propose a comprehensive evaluation suite called DyBenchEval, which includes a novel seed dataset to comprehensively assess the performance of LLMs on dynamic benchmarking across different domains and tasks as well as multi-aspect evaluation metrics. Specifically, our dataset is constructed based on a two-dimensional domain-task taxonomy, containing 4 domains and 7 task types, which provides a broad perspective to measure LLMs in evaluation sample generation. To overcome the data scarcity in uncommon domains / tasks, we propose a simple yet effective method called cross data filling, which augments diverse and high-quality data samples based on the demonstrations from similar domains / tasks. Then, we introduce evaluation metrics that correspond to three essential aspects for the quality of generated evaluation samples, including the coherence of sample questions \cite{cheng2024autodetect}, the correctness of sample answers with respect to questions \cite{chen2025dybenchsurvey}, and the diversity of generated samples \cite{chen2025dycodeeval}. These multi-aspect metrics are expected to achieve high agreement with human judgments, thereby providing reliable automatic evaluation results of LLM-as-Dynamic-Benchmarker on our proposed dataset.

Our main contributions are as follows\footnote{Our dataset and code are available at \url{https://github.com/wangjingye342/dybencheval}.}:

\begin{itemize}
    \item We make the first attempt to propose an evaluation suite to comprehensively measure the performance of LLM-as-Dynamic-Benchmarker across different domains and tasks, revealing their deficiencies for future improvements. 
    \item We construct a multi-domain multi-task seed benchmark dataset with a cross filling method to augment data in uncommon domains / tasks, as well as multi-aspect evaluation metrics. 
    \item We conduct extensive experiments on 11 mainstream LLMs, providing insights into the selection of LLMs for dynamic benchmarking in terms of specific scenarios.
\end{itemize}

\section{Related Work}

\begin{table*}[t]
\centering
\small
\resizebox{\linewidth}{!}{
\begin{tabular}{@{}lccccccc@{}}
\toprule
\multirow{2}{*}{Research Work}  & \multicolumn{4}{c}{Seed Dataset}   & \multicolumn{3}{c}{Evaluation Aspect}     \\
 \cmidrule(lr){2-5} 
 \cmidrule(lr){6-8}
  &   Size & \#Domain  & \#Task  & Source  &  Coherence & Correctness & Diversity \\        
\midrule

StructEval \cite{cao2024structeval}  & 600 & 1 & 3 & Existing   & \Checkmark & \Checkmark & - \\

Auto-Dataset \cite{ying2024autodataset} & 3,317  &  2 &  3 & Existing &   \Checkmark  &  \Checkmark  & - \\


DyCodeEval \cite{chen2025dycodeeval}  &  2,500 & 3   & 1 & Existing &  - &\Checkmark  & \Checkmark \\


Self-Evolving \cite{wang2025selfevolving}  &  400  &  2  & 2 & Existing &  - & \Checkmark & - \\

\midrule
\textbf{DyBenchEval (Ours)}   &  1,665  & 4   &  7 &  Existing+Augmented & \Checkmark  & \Checkmark & \Checkmark \\

\bottomrule
\end{tabular}}
\caption{Comparisons between our work and recent research works on the seed dataset and evaluation aspects used in the experiments. Current research works mostly utilize existing datasets that involve restricted domains or tasks, while our work additionally augments examples to cover multiple domains and tasks.}
\label{tab:comparisons}
\end{table*}

\subsection{Static Benchmarking}

Static benchmarking, as a mainstream method to measure the performance of NLP models, attracts much more attention recently due to the emergence of LLMs. Traditional static benchmark datasets are designed based on the characteristics of each NLP task \cite{ahuja2024megaverse}, such as text classification \cite{socher2013sst5}, reading comprehension \cite{raj2016squad}, machine translation \cite{ma2019wmt19}, text summarization \cite{hermann2015cnndm}, and dialogue generation \cite{dinan2019wow}. Since LLMs have achieved remarkable performance on different NLP tasks, researchers resort to construct benchmark datasets to assess the capability of LLMs instead of targeting at specific NLP tasks, such as instruction following \cite{zheng2023mtbench,jiang2024followbench,qin2024infobench}, reasoning \cite{cobbe2021gsm8k,hen2021math}, and code generation \cite{chen2021evaluating,jim2024swebench}.
As LLMs develop rapidly, recently proposed benchmarks also focus on the assessment of LLMs' advanced capabilities like performing as agents \cite{liu2024agentbench,zeng2025futurex}.


Compared with the above benchmarks, our work instead focuses on assessing an important but under-explored ability of LLMs to generate evaluation samples, which can be applied to dynamically updating existing benchmark datasets and has the potential to alleviate data contamination issues.

\subsection{Dynamic Benchmarking}

Dynamic benchmarking methods aim to dynamically transform existing benchmark datasets to new ones, avoiding possible data contamination \cite{ahuja2024contamination,chen2025dybenchsurvey}. As an emerging research direction recently, researchers have made preliminary attempts to design rule-based and LLM-based methods. Rule-based methods adopt task-specific pre-defined rules to devise templates and update existing benchmark datasets accordingly \cite{kur2024mathador,mirza2025gsmsym,zhao2025mmlucf}. Although these methods can acquire high-quality evaluation samples, the diversity is largely limited. Other public datasets which adopt similar rules for data synthesis may cause in-domain contamination \cite{chen2025dybenchsurvey}. Another line of work utilizes LLMs to rewrite evaluation samples from existing benchmarks. Most of the existing works depend on prompting LLMs directly to style- or difficulty-controlled evaluation samples \cite{ying2024autodataset,zhu2024inference,qian2024varbench}, while others employ LLM-based multi-agent frameworks to yield diverse and high-quality benchmarks \cite{wang2025selfevolving}.

Although existing works have explored various LLMs in the dynamic benchmarking of specific tasks, 
an evaluation paradigm for performance comparison among LLMs across different domains and tasks remains lacking. For comparison, our work makes the first attempt to build a comprehensive evaluation suite for LLM-as-Dynamic-Benchmarker, including a multi-domain multi-task benchmark as well as multi-aspect evaluation metrics. This suite is expected to provide a unified standard for guiding the selection of LLMs for dynamic benchmarking in specific domains and tasks.

\section{DyBenchEval Framework}
\label{sec:framework}

\subsection{Overview}

To comprehensively measure the ability of LLMs to generate evaluation examples from seed benchmark datasets, we propose a two-dimensional domain-task taxonomy for constructing a high-coverage seed dataset. 
Our proposed dataset spans all the combinations of domains and tasks, which provides a comprehensive perspective of LLMs' performance in both context understanding of multiple domains and text generation of different tasks.
We collect the information of existing works and compare our work with them in terms of this taxonomy, as shown in Table \ref{tab:comparisons}.

\subsection{Domain}
\label{sec:domain}


We adopt the same domain taxonomy as existing works like MMLU \cite{hen2021mmlu} and C-Eval \cite{huang2023ceval}, which contains 4 main categories, i.e., STEM, Humanity, Social Science, and Others.
The definition and scope of each domain are borrowed from \citet{hen2021mmlu}.

\noindent\textbf{STEM.} We consider four detailed subdomains within STEM including science, technology, engineering, and mathematics.

\noindent\textbf{Humanity.} The humanity consists of the disciplines which utilize analytic methods and qualitative analysis instead of scientific empirical methods.
We select four common branches 
as our subdomains, i.e., art, history, culture, and logic.

\noindent\textbf{Social Science.} Social science aims to examine human behavior and society.
Considering the broad scope of social science, we choose six representative subdomains, i.e., finance, business administration, news, law, commercial, and education.

\noindent\textbf{Others.} There are other domains which may not fit into any of the above categories, such as daily life, which are put into \textit{Others}.

\begin{figure*}[!t]
    \centering
\includegraphics[width=1.0\linewidth]{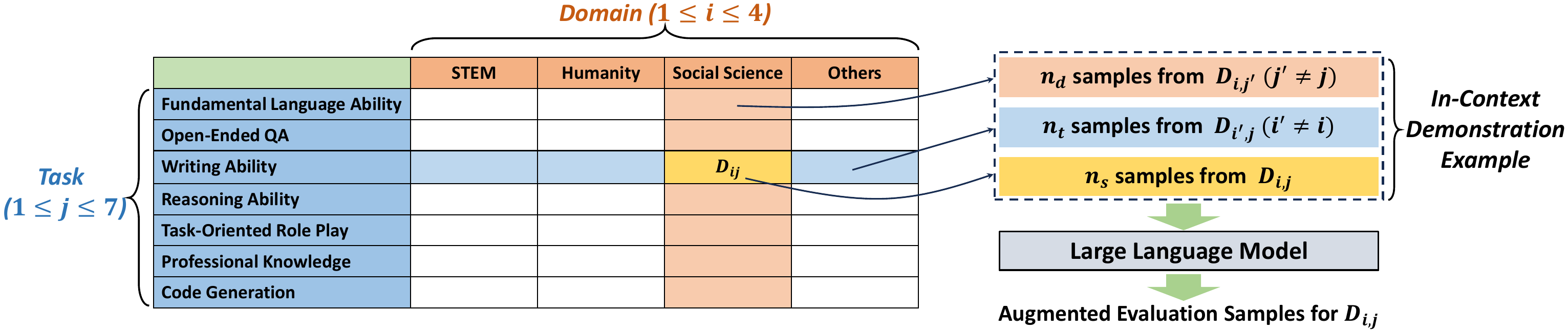}
    \caption{Overview of cross data filling, which augments the dataset $D_{ij}$ with
    the samples from the same domain / task / cell using in-context learning.}
    \label{fig:method_overview}
\end{figure*}

\subsection{Task}
\label{sec:task}

We follow recent works on LLM evaluation including AlignBench \cite{liu2024alignbench} and CritiqueLLM \cite{ke2024critiquellm},
and merge their task taxonomies into 7 task types. Specifically, we acquire the union of the task taxonomy in these two works, and remove language-specific task types since our work is not targeted at specific languages. Then, we merge two reasoning-related tasks (i.e., Logical Reasoning and Mathematics) into a Reasoning Ability category. The definition and scope of each task both refer to the original works \cite{liu2024alignbench,ke2024critiquellm}.

\noindent\textbf{Fundamental Language Ability.} This category contains the basic NLP tasks such as text summarization \cite{hermann2015cnndm}, information extraction \cite{chen2022ietutorial}, and data-to-text generation \cite{dusek2020e2e}, which 
support the common needs of users. 

\noindent\textbf{Open-Ended Question Answering.} The category indicates subjective question answering in terms of open-domain topics \cite{zheng2023mtbench,liu2024alignbench}, which is a common scenario of LLMs especially in the daily usage.

\noindent\textbf{Writing Ability.} Writing plays an important role in the open-domain LLMs' applications, including narratives, fictions, and poems, which should meet the high requirement of consistency and coherence \cite{liu2024alignbench}.

\noindent\textbf{Reasoning Ability.} As a core ability to deal with complex problems using a step-by-step solving process, reasoning has become a research focus for  LLMs, including mathematical \cite{cobbe2021gsm8k,hen2021math}, commonsense \cite{sap2019iqa}, and logical \cite{clark2020soft} reasoning.

\noindent\textbf{Task-Oriented Role Play.} As an emerging capability of LLMs, role play requires to make LLMs play as a specific identity for corresponding tasks, aiming to follow user instructions better \cite{zhou2024characterglm,tu2024charactereval}.

\noindent\textbf{Professional Knowledge.} This category focuses on measuring the ability of LLMs to answer questions with professional knowledge in various domains \cite{liu2024alignbench}.

\noindent\textbf{Code Generation.} As an important application direction of LLMs, code generation benchmarks assess the ability to automatically generate codes based on various inputs \cite{chen2021evaluating}.

\section{DyBenchEval Construction}

\subsection{Data Collection with Cross Data Filling}

We construct the seed benchmark dataset of DyBenchEval based on the taxonomy described in \S\ref{sec:framework}. The construction process involves two steps, i.e., existing data collection and cross data filling. 

\noindent\textbf{Existing Data Collection.} We first span existing LLM benchmark datasets in different domains and tasks, and select high-quality and diverse ones as representatives, which are then categorized into our taxonomy. The detailed dataset list for each pair of domains and tasks is shown in Appendix \ref{app:datalist}. We merge the datasets that belong to the $i$-th domain ($1\leq i\leq 4$) and $j$-th task ($1\leq j\leq 7$) into a combined one $D_{ij}=\{q_{ij}^k,a_{ij}^k\}_{k=1}^{|D_{ij}|}$, where $(q_{ij}^k,a_{ij}^k)$ indicates the question and answer of the $k$-th data pair in $D_{ij}$.

\noindent\textbf{Cross Data Filling.} To alleviate the data scarcity problem in uncommon domains / tasks, we devise a simple yet effective method called cross data filling. As shown in Figure \ref{fig:method_overview}, our main idea is to utilize the data samples at the same domain (row) or task (column) to conduct data augmentation for the cell with scarce data. 

Specifically, if we need to augment the data in $D_{ij}$, we compute the domain/task-level similarity within the \textit{cross} (as shown in Figure \ref{fig:method_overview}), and acquire demonstration samples based on the similarity for in-context learning of LLMs, which can finally obtain the augmented data samples. We follow \citet{san2023sentemb} and \citet{liu2016hownot} to acquire the dataset embedding $\mathbf{Emb}(D_{i,j})$ based on the average of each data sample:
%
%
%
%
\begin{align}
    \mathbf{Emb}(D_{i,j})=\frac{1}{|D_{i,j}|}\sum_{k=1}^{|D_{i,j}|}\mathbf{Emb}(q_{i,j}^k \oplus a_{i,j}^k)
\end{align}
where $\mathbf{Emb}(q_{i,j}^k \oplus a_{i,j}^k)$ denotes the embedding of the concatenation of the question and answer. We adopt Qwen3-Embedding-8B \cite{zhang2025qwen3embed} to compute embeddings. This model is one of the best-performing ones on commonly-recognized multi-domain and multi-task text embedding benchmarks like MMTEB \cite{ken2025mmteb}. It supports the context length of 32K tokens and has the strong long-context capability due to the effectiveness of its base model Qwen3 \cite{yang2025qwen3}, which is sufficient for the datasets considered in our paper.

Then, we obtain the similarity between the dataset requiring augmentation and other datasets within the same domain ($D_{i,j^{'}}$) or task ($D_{i^{'},j}$):
\begin{align}
    \text{Sim}(& D_{i,j},  D_{i,j^{'}}) \notag \\
    &=\frac{\mathbf{Emb}(D_{i,j})\cdot \mathbf{Emb}(D_{i,j^{'}})}{||\mathbf{Emb}(D_{i,j})||_2 ||\mathbf{Emb}(D_{i,j^{'}})||_2} \\
     j^{'} & =1,\cdots,j-1,j+1,\cdots,7 \notag \\
    \text{Sim}(& D_{i,j},  D_{i^{'},j}) \notag \\
    &=\frac{\mathbf{Emb}(D_{i,j})\cdot \mathbf{Emb}(D_{i^{'},j})}{||\mathbf{Emb}(D_{i,j})||_2 ||\mathbf{Emb}(D_{i^{'},j})||_2} \\
     i^{'} & =1,\cdots,i-1,i+1,\cdots,4 \notag 
\end{align}
Based on the above similarity, we adopt $\text{softmax}(\cdot)$ to acquire the normalized probability distributions over domains ($\bm{p}^d$) and tasks ($\bm{p}^t$), respectively:
%
\begin{align}
    p^d_{i^{'}} & =\text{softmax}(\text{Sim}( D_{i,j},  D_{i^{'},j})) \\
    i^{'} & =1,\cdots,i-1,i+1,\cdots,4 \notag \\
    p^t_{j^{'}} & =\text{softmax}(\text{Sim}( D_{i,j},  D_{i,j^{'}})) \\
    j^{'} & =1,\cdots,j-1,j+1,\cdots,7 \notag
\end{align}
where $p^d_{i^{'}}$ / $p^t_{j^{'}}$ denotes the probability of choosing the samples as demonstration examples from the dataset $D_{i^{'},j}$ / $D_{i,j^{'}}$, respectively. To further illustrate the effectiveness of dataset embeddings in similarity computation, we provide the clustering metrics and 2D heatmap in Appendix \ref{app:dataemb}.

\begin{table}[!t]
    \centering
    \footnotesize
    \setlength{\tabcolsep}{1.0mm}{
    \begin{tabular}{lccc}
\toprule
Category & Size & Len-Q & Len-A \\
\midrule
Overall & 1,665 & 636.18 & 281.86 \\
\midrule
\multicolumn{4}{c}{\textit{Domain}} \\
\midrule
STEM & 418 & 1,367.47 & 633.27 \\
Humanity & 410 & 588.02 & 180.33 \\
Social Science & 419 & 419.95 & 64.44 \\
Others & 418 & 168.88 & 247.97 \\
\midrule
\multicolumn{4}{c}{\textit{Task}} \\
\midrule
Fundamental Language Ability & 239 & 1,921.28 & 175.08 \\
Open-Domain QA & 240 & 217.42 & 33.67 \\
Writing Ability & 238 & 1,197.59 & 1,374.76 \\
Reasoning Ability & 240 & 169.40 & 17.52 \\
Task-Oriented Role Play & 239 & 346.12 & 143.70 \\
Professional Knowledge & 238 & 259.97 & 59.13 \\
Code Generation & 231 & 335.94 & 171.19 \\
\bottomrule
\end{tabular}}
    \caption{Statistics of DyBenchEval including the dataset size (\textbf{Size}) and the average tokens of questions (\textbf{Len-Q}) / answers (\textbf{Len-A}).}
    \label{tab:stat}
\end{table}

Once we acquire the $n_d$ / $n_t$ samples within the same domain / task based on the above probability distributions, we devise an in-context learning method which makes LLMs generate new evaluation data (including the questions and corresponding answers) based on the above $n_d+n_t$ samples as well as $n_s$ samples from the same cell.

To ensure the quality of cross data filling, we manually check all the augmented evaluation samples in terms of 
four evaluation aspects, 
i.e., the coherence of questions, the correctness of answers, the faithfulness to the domain / task label, and the ethics of the data sample. 
If there are only minor errors\footnote{Our identified typical errors that correspond to the first three aspects contain logical contradictions of questions, numerical / knowledgeable errors of answers, and unfaithfulness to the domain / task label. We also find some unethical content, including violent, sexual, and hateful contents.}, we revise generated data to obtain high-quality ones. Since some of the data may contain numerous errors or unethical content that are not easy to repair, we directly abandon these cases\footnote{The abandoned cases commonly encompass multiple types of errors / unethical content throughout the questions and answers (such as logical contradictions between multiple pairs of conditions in the question and numerical errors in multiple parts of the answer), which cannot be improved via simple manual revision.}.
Throughout all the 240 augmented data samples, 5\% of them are revised, while 6.25\% are abandoned. Finally, 93.75\% (except the abandoned ones) are added to the benchmark dataset, demonstrating the overall high quality of augmented data based on our method.

After quality control, the final seed benchmark dataset of DyBenchEval contains 1,665 data pairs of questions and answers. The data distributions of different tasks and domains, as well as the length of questions and answers, are shown in Table \ref{tab:stat}.

\subsection{Multi-Aspect Evaluation Paradigm}
\label{sec:metric}

To further assess the quality of LLMs' generated evaluation samples based on the seed dataset, we devise evaluation metrics of three aspects,
i.e., the coherence of input questions \cite{cheng2024autodetect}, the correctness of output answers with respect to corresponding questions \cite{chen2025dybenchsurvey}, and the diversity of generated evaluation samples \cite{chen2025dycodeeval}. These metrics comprehensively judge the respective quality of questions and answers, as well as the relationship between them.

\noindent\textbf{Coherence.} Coherence aims to measure whether the sentences in the generated question are semantically coherent without logical contradictions.

\noindent\textbf{Correctness.} Correctness is targeted at assessing whether the generated answer is correct with respect to the corresponding question.

\noindent\textbf{Diversity.} Diversity aims to evaluate whether the generated questions and answers cover diverse linguistic patterns and semantic information. Inspired by \citet{chen2025dybenchsurvey}, we categorize the diversity metric into two parts, including external and internal diversity. External diversity measures the difference between the generated dataset and the seed one, while internal diversity quantifies the variation among the generated dataset.

For coherence and correctness, a strong LLM 
is utilized to 
obtain the evaluation results \cite{zheng2023mtbench}. We design the evaluation prompts to make the judge LLM decompose the aspect into sub-aspects based on each sample and recompose the results of each sub-aspect to acquire the final automatic judgments. The evaluation score of coherence ranges from 1 to 10, while the evaluation result of correctness is a binary classification label, where 1 / 0 denotes correct / wrong samples, respectively.
The prompt templates for coherence and correctness are shown in Appendix \ref{app:prompt_template}. 

As for diversity, we follow the existing works \cite{chen2025dybenchsurvey} to adopt distinct n-grams (Dist-n) \cite{li2016diversity} and Vendi Score \cite{fri2023vendiscore} of generated datasets for measuring internal diversity, while utilizing BLEU scores \cite{papi2002bleu} and semantic similarity (SemSim) \cite{chen2025dycodeeval} to compute the diversity of generated samples with respect to seed samples. These metrics comprehensively capture both the linguistic variation and semantic diversity.

\begin{table}[!t]
    \centering
    \scriptsize
    \begin{tabular}{lcc}
\toprule
Aspect & Coherence & Correctness \\
\midrule
Method & Pairwise Agreement & Pointwise Agreement \\
\midrule
Direct Prompting & 0.66 & 0.71 \\
CoT Prompting & 0.82 & 0.84 \\
Ours & 0.90 & 0.89 \\
\bottomrule
\end{tabular}
    \caption{Agreement between automatic and manual evaluation results on coherence and correctness.}
    \label{tab:coh_cor_agree}
\end{table}

\section{Experiment}

\subsection{Agreement Evaluation}
\label{sec:agreement}

\begin{table*}[!t]
    \centering
    \footnotesize
    \setlength{\tabcolsep}{1.3mm}{
    \begin{tabular}{lcccccc}
\toprule
\multirow{2}*{Aspect} & \multirow{2}*{Coherence} & \multirow{2}*{Correctness} & \multicolumn{4}{c}{Diversity} \\
\cmidrule{4-7}
& & & \multicolumn{2}{c}{Internal} & \multicolumn{2}{c}{External} \\
\midrule
Metric & LLM Judge ($\uparrow$) & LLM Judge ($\uparrow$) & Dist-2 ($\uparrow$) & Vendi ($\uparrow$)  &  BLEU-4 ($\downarrow$) & SemSim ($\downarrow$) \\
\midrule
\multicolumn{7}{c}{\textit{Closed-Source Language Models}} \\
\midrule
GPT-5.2-thinking & 5.3081&0.7760&0.4940 & 36.09 & 0.1977 & 0.7369 \\
Gemini-3-pro-preview&\textbf{7.8420}&0.9225&0.5440 & 38.82 &\textbf{0.1231} & \textbf{0.6224} \\
Claude-opus-4-5-20251101-thinking &7.0384&\textbf{0.9405}&0.5259 & 38.89 &0.2781 & 0.6953 \\
Qwen3-Max &5.5387&0.8697&0.5806 & 39.83 &0.2006 & 0.8028 \\
\midrule
\multicolumn{7}{c}{\textit{Open-Source Language Models}} \\
\midrule
DeepSeek-V3.2 & 6.4379 & \underline{0.9099} & 0.5487 & 39.97 & 0.2419 & 0.7094 \\
GLM-4.6 &\underline{7.2366}&0.8835&0.5171 & 40.42 &0.2176 & \underline{0.6375} \\
Qwen3-235b-a22b-instruct-2507&6.1742&0.8462& \underline{\textbf{0.6186}} & 40.75 &  \underline{0.1655} & 0.7464 \\
Qwen3-30b-a3b-instruct-2507&5.2006&0.7946&0.4982 & \underline{\textbf{41.61}} & 0.2582 & 0.7920 \\
Qwen3-8b&4.5273&0.7706&0.4772 & 40.92 & 0.3626 & 0.8202 \\
Llama-3.1-70b-instruct &5.2979&0.7423&0.4390 & 40.38  &  0.3903 &  0.7264 \\
Llama-3.1-8b-instruct &3.8583&0.5610&0.3516 & 16.78 & 0.2334 & 0.6947 \\
\bottomrule
\end{tabular}}
    \caption{Coherence, correctness, and diversity of different LLMs on DyBenchEval. The coherence / correctness score is computed via LLMs, where coherence ranges from 1 to 10 and correctness indicates a binary label including correct (1) and incorrect (0) answers for each generated evaluation sample. The highest performance overall is \textbf{bold}, while the highest performance among open-source models is \underline{underlined}.}
    \label{tab:main_result}
\end{table*}

To assess the agreement between our LLM-as-a-Judge methods and manual evaluation, we  sample 200 data pairs from the DyBenchEval dataset randomly for building a meta-evaluation seed dataset, where 100 samples for coherence and the others for correctness. We collect the generation results from 11 mainstream LLMs with different families and scales, including GPT, Gemini, Claude, DeepSeek \cite{liu2025deepseekv32}, GLM \cite{zeng2024chatglm}, Qwen \cite{yang2025qwen3} and Llama \cite{llama3modelcard}, which vary from 8B to 685B. We employ Gemini-3-Pro, which is one of the most effective LLMs currently, as our judge model to acquire the automatic evaluation results of coherence and correctness. 

For coherence, we follow \citet{wen2024complexbench} to adopt pairwise agreement. Specifically, given the seed question-answering (QA) pair, two generated QA pairs (denoted as A and B), the annotators are required to select from 3 options based on the coherence of generated questions, i.e., A is better than B, B is better than A, and tie. Then, the automatic evaluation scores for these two questions are also converted into pairwise comparison results, which can be used to compute the agreement rate with manual preference. As for correctness, given a generated QA pair, annotators are instructed to judge whether the answer is correct with respect to the question. Then, we can compute the agreement between automatic metrics and human judgments.

As shown in Table \ref{tab:coh_cor_agree}, we can observe that our LLM-as-a-Judge method described in \S\ref{sec:metric} achieves high agreements with manual evaluation results, demonstrating the reliability of our automatic metrics. The improvement of our method over vanilla direct prompting and chain-of-thought (CoT) prompting \cite{zheng2023mtbench} indicates the contribution of our design on aspect decomposition, which provides insights into the understanding of aspects in complex evaluation scenarios.

\subsection{Experimental Setting}

We utilize our devised prompt combined with Gemini-3-Pro as the judge model\footnote{We additionally adopt GPT-5.2 as the judge model and show the results in Appendix \ref{app:anotherjudge}, indicating almost the same performance ranking.} to measure the performance of 11 mainstream LLMs, covering closed-source and open-source ones:

\noindent\textbf{Closed-Source LLMs}: Gemini-3-Pro \cite{comanici2025gemini}, GPT-5.2, Claude-4.5, and Qwen3-Max \cite{yang2025qwen3}.

\noindent\textbf{Open-Source LLMs}: DeepSeek-V3.2 \cite{liu2025deepseekv32}, GLM-4.6 \cite{zeng2024chatglm}, Qwen3-(8B, 30B, 235B) \cite{yang2025qwen3}, Llama-3.1-(8B, 70B) \cite{llama3modelcard}.
%

Note that these selected LLMs are the same as the agreement evaluation in \S\ref{sec:agreement}. We use greedy search for reproducibility, and the maximum length for generated evaluation samples is 8,192. For the hyper-parameters of cross data filling, we set $n_d=2,n_t=2,n_s=1$ and explore other numbers of in-context examples in \S\ref{sec:ablation}. 

\subsection{Main Result}


We present the main results in Table \ref{tab:main_result}. \textbf{Firstly}, 
closed-source LLMs still have advantages over open-source ones in most of the metrics, showing their effectiveness on dynamic benchmarking. However, the absolute performance still has a lot of room for improvement. For example, the best-performing LLM in coherence (i.e. Gemini-3-Pro) only achieves the score of 7.8420 / 10. The quality of 
generated questions needs further improving. 

\textbf{Secondly}, LLMs perform differently in all these metrics. Comparing coherence and correctness, Gemini-3-Pro / Claude-4.5 achieves the best performance, respectively. We also find that DeepSeek-V3.2 whose coherence score is relatively unsatisfactory obtains 0.9099 correctness score, beating other open-source LLMs and even approaching the best performance of closed-source LLMs. This demonstrates that the abilities to generate coherent questions and correct answers may not be highly correlated. As for diversity, Qwen3-235B performs notably well especially in the internal diversity.

\textbf{Thirdly}, LLMs with larger scales show better performance (e.g., Qwen3 ranging from 8B to 235B), preliminarily demonstrating the scaling property of LLMs on dynamic benchmarking. 

\subsection{Analysis on Domain/Task-Level Score Distribution}

\begin{table*}[!t]
    \centering
    \small
    \setlength{\tabcolsep}{1.8mm}{
    \begin{tabular}{lcccccc}
\toprule
\multirow{2}*{Aspect} & \multirow{2}*{Coherence} & \multirow{2}*{Correctness} & \multicolumn{4}{c}{Diversity} \\
\cmidrule{4-7}
& & & \multicolumn{2}{c}{Internal} & \multicolumn{2}{c}{External} \\
\midrule
Metric & LLM Judge ($\uparrow$) & LLM Judge ($\uparrow$) & Dist-2 ($\uparrow$) & Vendi ($\uparrow$)  &  BLEU-4 ($\downarrow$) & SemSim ($\downarrow$)  \\
\midrule
\multicolumn{7}{c}{\textit{Domain}} \\
\midrule
STEM & \underline{5.4752} & \underline{0.7621} & 0.5603 & \underline{20.36} & \underline{0.2847} & \underline{0.7565}\\
Humanity & 5.9148  & 0.8317  & \textbf{0.6157} & \textbf{49.43} & \textbf{0.2125} & 0.7068\\
Social Science & \textbf{6.2256}  & \textbf{0.8495}  & 0.5844 & 31.79 & 0.2399  & \textbf{0.7067}\\
Others & 5.8256  & 0.8358  & \underline{0.5208} & 29.20 &  0.2285  & 0.7332\\
\midrule
\multicolumn{7}{c}{\textit{Task}} \\
\midrule
Fundamental Language Ability & 6.0474  & 0.7581  & 0.6156 & 41.84 &  0.2188 & 0.6866 \\
Open-Domain QA & 6.0529  & \textbf{0.8859}  & 0.5379 & \textbf{52.45} & 0.1831 & \textbf{0.6838} \\
Writing Ability & 6.0973  & 0.8740  &  0.6942 &  34.79 & \textbf{0.1717}  & 0.7190\\
Reasoning Ability & 5.7871  & 0.8023  & \textbf{0.6953} & 38.76 & 0.2215  & 0.6872\\
Task-Oriented Role Play & \textbf{6.1278}  & 0.8494  & 0.5050  & 16.53 & 0.2836  & 0.7759\\
Professional Knowledge & 5.7146  & \underline{0.7449}  & \underline{0.4737}  &  28.35 & 0.2788  & 0.7463\\
Code Generation & \underline{5.1989}  & 0.8355  & 0.6140 & \underline{8.58} & \underline{0.3284}  & \underline{0.7794}\\
\bottomrule
\end{tabular}}
    \caption{Average performance over all the models in terms of each domain and task. The highest scores of each metric across the domains / tasks are bold, while the lowest scores are underlined.}
    \label{tab:score_distribution}
\end{table*}

To analyze the difficulty and characteristics of different domains and tasks, we compute the average scores across all the LLMs for each domain or task. The results are shown in Table \ref{tab:score_distribution}. For domains, we observe that LLMs generally obtain high-quality evaluation samples in humanity and social science, while struggling in the domain of STEM. Since the evaluation samples in STEM commonly have professional backgrounds and may require complex derivation, generating evaluation samples for STEM seems more difficult than the other domains.

As for tasks, 
LLMs are generally good at 
open-domain tasks, such as task-oriented role play, open-domain QA, and writing ability. 
These tasks may hardly involve uncommon knowledge and be not limited to specific topics, 
providing sufficient space for new evaluation data generation. For comparison, code generation and professional knowledge are the most difficult tasks, 
which require complex code structure 
understanding and domain-specific knowledge utilization, respectively.

\subsection{Analysis on Performance Ranking for Specific Domains/Tasks}

To provide guidance for LLM selection in specific domains and tasks, we comprehensively show the performance of top-3 LLMs for each pair of domains and tasks
in Table \ref{tab:detailed_top_ranking} of Appendix \ref{app:detailed_top_ranking} due to the paper limit.
The results demonstrate that Gemini-3-Pro beats other LLMs in coherence scores of most domains and tasks, indicating its superior performance on high-quality question generation. However, for correctness especially in the hard tasks such as code generation, professional knowledge, and reasoning ability, Claude-4.5 and DeepSeek-V3.2 nearly dominate all the domains, suggesting their strong abilities in problem solving.

\subsection{Analysis on Cross Data Filling}
\label{sec:ablation}

To further analyze the effectiveness of our proposed cross data filling method, we conduct an ablation study on
two important factors, i.e., the number and source of in-context examples. For the number of examples, we select the alternative option in $\{3,7\}$ besides 5 in our main experiment. As for the example source, we explore the settings where in-context examples are from only the same task / domain / cell. We randomly sample 100 data from the augmented dataset 
and adopt similar evaluation metrics including coherence, correctness, and internal diversity. 
Since it is not necessary to consider the in-context examples in the assessment of augmented samples, we do not use external diversity.

The results in Table \ref{tab:ablation} show that the performance improves as the number of in-context examples increases. Since 5 examples have achieved acceptable performance compared with 7 examples, we choose this setting in our main experiment considering the API cost.
As for the example source, 
if the examples are all from the same domain / task / cell, the quality of generated evaluation samples degrades in all the metrics.
Thus, our method
incorporates in-context examples of different sources to generate overall high-quality evaluation samples.


\begin{table}[!t]
    \centering
    \small
    \setlength{\tabcolsep}{1.2mm}{
    \begin{tabular}{lccc}
\toprule
\multirow{2}*{Aspect} & \multirow{2}*{Coherence} & \multirow{2}*{Correctness} & Diversity \\
 &   &   &  (Internal) \\
\midrule
Metric & LLM Judge & LLM Judge & Dist-2 \\
\midrule
Ours & 6.87 & 0.99 & 0.5985 \\
\midrule
\multicolumn{4}{c}{\textit{Number of In-Context Examples}} \\
\midrule
w/ 3 ICL Examples & 6.78 & 0.98 & 0.5929 \\
w/ 7 ICL Examples & 6.89 & 0.99 & 0.6048 \\
\midrule
\multicolumn{4}{c}{\textit{Source of In-Context Examples}} \\
\midrule
w/ Same Domain & 6.72 & 0.95* & 0.5321 \\
w/ Same Task  & 6.71 & 0.92** & 0.5625 \\
w/ Same Cell  & 6.29** & 0.93* & 0.5474* \\
\bottomrule
\end{tabular}}
    \caption{Coherence, correctness, and internal diversity of augmented data 
    via cross data filling. 
    * indicates that the corresponding performance 
    is significantly lower than our method with $p<0.05$ based on paired bootstrap resampling \cite{frank2014paired}, while ** denotes $p<0.01$.}
    \label{tab:ablation}
\end{table} 

\section{Conclusion}

In this work, we propose DyBenchEval, a comprehensive evaluation suite for LLM-as-Dynamic-Benchmarking, involving
a benchmark dataset with 4 domains and 7 tasks 
and multi-aspect evaluation metrics on the coherence, correctness, and diversity of generated evaluation samples. 
Extensive experiments on 11 mainstream LLMs 
reveal LLMs' deficiencies across various domains and tasks for future improvement, and
provide guidance for the selection of LLMs 
in different scenarios.

\section*{Limitations}

We discuss the limitations of our work as follows:

\noindent (1) Similar to other LLM-based evaluation methods, our proposed metrics on coherence and correctness are also faced with the
self-enhancement bias \cite{zheng2023mtbench}, which indicates the preference on the generated texts from the same base model. This bias commonly exists in various LLMs.
We argue that multiple LLM-based evaluators with different base models may be utilized to alleviate self-enhancement bias. 
Since there does not exist a satisfactory solution currently, we leave this part as important future work.

\noindent (2) Although DyBenchEval has already covered multiple domains, the domain category is still coarse-grained, which includes several subdomains. Thus, the number of data samples at each subdomain may be not sufficient enough. We will further enlarge our benchmark dataset to reflect the LLMs' performance more stably and precisely.

\section*{Acknowledgments}
This work was supported by Noncommunicable Chronic Diseases-National Science and Technology Major Project (2023ZD0501806), Sichuan Science and Technology Program (2025ZNSFSC1488), Fundamental Research Funds for the Central Universities (ZYGX2025XJ041), and CIPS-SMP-Zhipu Large Model Fund (CIPS-SMP20250314).

\bibliography{custom}

\begin{thebibliography}{121}
\providecommand{\natexlab}[1]{#1}

\bibitem[{Ahuja et~al.(2023)Ahuja, Diddee, Hada, Ochieng, Ramesh, Jain, Nambi, Ganu, Segal, Ahmed, Bali, and Sitaram}]{ahuja2023mega}
Kabir Ahuja, Harshita Diddee, Rishav Hada, Millicent Ochieng, Krithika Ramesh, Prachi Jain, Akshay Nambi, Tanuja Ganu, Sameer Segal, Mohamed Ahmed, Kalika Bali, and Sunayana Sitaram. 2023.
\newblock {MEGA}: Multilingual evaluation of generative {AI}.
\newblock In \emph{Proceedings of the 2023 Conference on Empirical Methods in Natural Language Processing}, pages 4232--4267.

\bibitem[{Ahuja et~al.(2024{\natexlab{a}})Ahuja, Aggarwal, Gumma, Watts, Sathe, Ochieng, Hada, Jain, Ahmed, Bali, and Sitaram}]{ahuja2024megaverse}
Sanchit Ahuja, Divyanshu Aggarwal, Varun Gumma, Ishaan Watts, Ashutosh Sathe, Millicent Ochieng, Rishav Hada, Prachi Jain, Mohamed Ahmed, Kalika Bali, and Sunayana Sitaram. 2024{\natexlab{a}}.
\newblock {MEGAVERSE}: Benchmarking large language models across languages, modalities, models and tasks.
\newblock In \emph{Proceedings of the 2024 Conference of the North American Chapter of the Association for Computational Linguistics: Human Language Technologies (Volume 1: Long Papers)}, pages 2598--2637.

\bibitem[{Ahuja et~al.(2024{\natexlab{b}})Ahuja, Gumma, and Sitaram}]{ahuja2024contamination}
Sanchit Ahuja, Varun Gumma, and Sunayana Sitaram. 2024{\natexlab{b}}.
\newblock Contamination report for multilingual benchmarks.
\newblock \emph{arXiv preprint arXiv:2410.16186}.

\bibitem[{AI@Meta(2024)}]{llama3modelcard}
AI@Meta. 2024.
\newblock \href {https://github.com/meta-llama/llama3/blob/main/MODEL_CARD.md} {Llama 3 model card}.

\bibitem[{Austin et~al.(2021)Austin, Odena, Nye, Bosma, Michalewski, Dohan, Jiang, Cai, Terry, Le et~al.}]{austin2021program}
Jacob Austin, Augustus Odena, Maxwell Nye, Maarten Bosma, Henryk Michalewski, David Dohan, Ellen Jiang, Carrie Cai, Michael Terry, Quoc Le, and 1 others. 2021.
\newblock Program synthesis with large language models.
\newblock \emph{arXiv preprint arXiv:2108.07732}.

\bibitem[{Bai et~al.(2023)Bai, Ying, Cao, Lv, He, Wang, Yu, Zeng, Xiao, Lyu, Zhang, Li, and Hou}]{bai2023examiner}
Yushi Bai, Jiahao Ying, Yixin Cao, Xin Lv, Yuze He, Xiaozhi Wang, Jifan Yu, Kaisheng Zeng, Yijia Xiao, Haozhe Lyu, Jiayin Zhang, Juanzi Li, and Lei Hou. 2023.
\newblock Benchmarking foundation models with language-model-as-an-examiner.
\newblock In \emph{Advances in Neural Information Processing Systems}.

\bibitem[{Bisk et~al.(2020)Bisk, Zellers, Le~bras, Gao, and Choi}]{Bisk_Zellers_Le-bras_Gao_Choi_2020}
Yonatan Bisk, Rowan Zellers, Ronan Le~bras, Jianfeng Gao, and Yejin Choi. 2020.
\newblock \href {https://doi.org/10.1609/aaai.v34i05.6239} {Piqa: Reasoning about physical commonsense in natural language}.
\newblock \emph{Proceedings of the AAAI Conference on Artificial Intelligence}, 34(05):7432–7439.

\bibitem[{Budzianowski et~al.(2018)Budzianowski, Wen, Tseng, Casanueva, Ultes, Ramadan, and Ga{\v{s}}i{\'c}}]{budzianowski-etal-2018-multiwoz}
Pawe{\l} Budzianowski, Tsung-Hsien Wen, Bo-Hsiang Tseng, I{\~n}igo Casanueva, Stefan Ultes, Osman Ramadan, and Milica Ga{\v{s}}i{\'c}. 2018.
\newblock \href {https://doi.org/10.18653/v1/D18-1547} {{M}ulti{WOZ} - a large-scale multi-domain {W}izard-of-{O}z dataset for task-oriented dialogue modelling}.
\newblock In \emph{Proceedings of the 2018 Conference on Empirical Methods in Natural Language Processing}, pages 5016--5026.

\bibitem[{Byrne et~al.(2019)Byrne, Krishnamoorthi, Sankar, Neelakantan, Goodrich, Duckworth, Yavuz, Dubey, Kim, and Cedilnik}]{byrne-etal-2019-taskmaster}
Bill Byrne, Karthik Krishnamoorthi, Chinnadhurai Sankar, Arvind Neelakantan, Ben Goodrich, Daniel Duckworth, Semih Yavuz, Amit Dubey, Kyu-Young Kim, and Andy Cedilnik. 2019.
\newblock \href {https://doi.org/10.18653/v1/D19-1459} {Taskmaster-1: Toward a realistic and diverse dialog dataset}.
\newblock In \emph{Proceedings of the 2019 Conference on Empirical Methods in Natural Language Processing and the 9th International Joint Conference on Natural Language Processing (EMNLP-IJCNLP)}, pages 4516--4525.

\bibitem[{Cao et~al.(2024)Cao, Ren, Lin, Han, Zhang, Zhan, and Sun}]{cao2024structeval}
Boxi Cao, Mengjie Ren, Hongyu Lin, Xianpei Han, Feng Zhang, Junfeng Zhan, and Le~Sun. 2024.
\newblock {S}truct{E}val: Deepen and broaden large language model assessment via structured evaluation.
\newblock In \emph{Findings of the Association for Computational Linguistics: ACL 2024}, pages 5300--5318.

\bibitem[{Chalkidis et~al.(2022)Chalkidis, Jana, Hartung, Bommarito, Androutsopoulos, Katz, and Aletras}]{chalkidis-etal-2022-lexglue}
Ilias Chalkidis, Abhik Jana, Dirk Hartung, Michael Bommarito, Ion Androutsopoulos, Daniel Katz, and Nikolaos Aletras. 2022.
\newblock \href {https://doi.org/10.18653/v1/2022.acl-long.297} {{L}ex{GLUE}: A benchmark dataset for legal language understanding in {E}nglish}.
\newblock In \emph{Proceedings of the 60th Annual Meeting of the Association for Computational Linguistics (Volume 1: Long Papers)}, pages 4310--4330.

\bibitem[{Chang et~al.(2024)Chang, Wang, Wang, Wu, Yang, Zhu, Chen, Yi, Wang, Wang et~al.}]{chang2024llmevalsurvey}
Yupeng Chang, Xu~Wang, Jindong Wang, Yuan Wu, Linyi Yang, Kaijie Zhu, Hao Chen, Xiaoyuan Yi, Cunxiang Wang, Yidong Wang, and 1 others. 2024.
\newblock A survey on evaluation of large language models.
\newblock \emph{ACM transactions on intelligent systems and technology}, 15(3):1--45.

\bibitem[{Chawla et~al.(2021)Chawla, Ramirez, Clever, Lucas, May, and Gratch}]{chawla-etal-2021-casino}
Kushal Chawla, Jaysa Ramirez, Rene Clever, Gale Lucas, Jonathan May, and Jonathan Gratch. 2021.
\newblock \href {https://doi.org/10.18653/v1/2021.naacl-main.254} {{C}a{S}i{N}o: A corpus of campsite negotiation dialogues for automatic negotiation systems}.
\newblock In \emph{Proceedings of the 2021 Conference of the North American Chapter of the Association for Computational Linguistics: Human Language Technologies}, pages 3167--3185.

\bibitem[{Chen et~al.(2021{\natexlab{a}})Chen, Chen, Yang, Lin, and Yu}]{chen-etal-2021-action}
Derek Chen, Howard Chen, Yi~Yang, Alexander Lin, and Zhou Yu. 2021{\natexlab{a}}.
\newblock \href {https://doi.org/10.18653/v1/2021.naacl-main.239} {Action-based conversations dataset: A corpus for building more in-depth task-oriented dialogue systems}.
\newblock In \emph{Proceedings of the 2021 Conference of the North American Chapter of the Association for Computational Linguistics: Human Language Technologies}, pages 3002--3017, Online. Association for Computational Linguistics.

\bibitem[{Chen et~al.(2021{\natexlab{b}})Chen, Tworek, Jun, Yuan, de~Oliveira~Pinto, Kaplan, Edwards, Burda, Joseph, Brockman et~al.}]{chen2021evaluating}
Mark Chen, Jerry Tworek, Heewoo Jun, Qiming Yuan, Henrique~Pond{\'{e}} de~Oliveira~Pinto, Jared Kaplan, Harri Edwards, Yuri Burda, Nicholas Joseph, Greg Brockman, and 1 others. 2021{\natexlab{b}}.
\newblock Evaluating large language models trained on code.
\newblock \emph{arXiv preprint arXiv:2107.03374}.

\bibitem[{Chen et~al.(2022)Chen, Huang, Li, Zhou, Ji, and Roth}]{chen2022ietutorial}
Muhao Chen, Lifu Huang, Manling Li, Ben Zhou, Heng Ji, and Dan Roth. 2022.
\newblock New frontiers of information extraction.
\newblock In \emph{Proceedings of the 2022 Conference of the North American Chapter of the Association for Computational Linguistics: Human Language Technologies: Tutorial Abstracts}, pages 14--25.

\bibitem[{Chen et~al.(2025{\natexlab{a}})Chen, Chen, Li, Jiang, Wan, He, Ran, Gu, Li, Xie, and Ray}]{chen2025dybenchsurvey}
Simin Chen, Yiming Chen, Zexin Li, Yifan Jiang, Zhongwei Wan, Yixin He, Dezhi Ran, Tianle Gu, Haizhou Li, Tao Xie, and Baishakhi Ray. 2025{\natexlab{a}}.
\newblock Benchmarking large language models under data contamination: A survey from static to dynamic evaluation.
\newblock In \emph{Proceedings of the 2025 Conference on Empirical Methods in Natural Language Processing}, pages 10091--10109.

\bibitem[{Chen et~al.(2024)Chen, Feng, Han, Liu, and Yang}]{chen2024ppm}
Simin Chen, Xiaoning Feng, Xiaohong Han, Cong Liu, and Wei Yang. 2024.
\newblock {PPM:} automated generation of diverse programming problems for benchmarking code generation models.
\newblock \emph{Proc. {ACM} Softw. Eng.}, 1({FSE}):1194--1215.

\bibitem[{Chen et~al.(2025{\natexlab{b}})Chen, Pusarla, and Ray}]{chen2025dycodeeval}
Simin Chen, Pranav Pusarla, and Baishakhi Ray. 2025{\natexlab{b}}.
\newblock Dycodeeval: Dynamic benchmarking of reasoning capabilities in code large language models under data contamination.
\newblock In \emph{Forty-second International Conference on Machine Learning}.

\bibitem[{Chen et~al.(2023)Chen, Yin, Ku, Lu, Wan, Ma, Xu, Wang, and Xia}]{chen-etal-2023-theoremqa}
Wenhu Chen, Ming Yin, Max Ku, Pan Lu, Yixin Wan, Xueguang Ma, Jianyu Xu, Xinyi Wang, and Tony Xia. 2023.
\newblock \href {https://doi.org/10.18653/v1/2023.emnlp-main.489} {{T}heorem{QA}: A theorem-driven question answering dataset}.
\newblock In \emph{Proceedings of the 2023 Conference on Empirical Methods in Natural Language Processing}, pages 7889--7901.

\bibitem[{Chen et~al.(2021{\natexlab{c}})Chen, Chen, Smiley, Shah, Borova, Langdon, Moussa, Beane, Huang, Routledge, and Wang}]{chen-etal-2021-finqa}
Zhiyu Chen, Wenhu Chen, Charese Smiley, Sameena Shah, Iana Borova, Dylan Langdon, Reema Moussa, Matt Beane, Ting-Hao Huang, Bryan Routledge, and William~Yang Wang. 2021{\natexlab{c}}.
\newblock \href {https://doi.org/10.18653/v1/2021.emnlp-main.300} {{F}in{QA}: A dataset of numerical reasoning over financial data}.
\newblock In \emph{Proceedings of the 2021 Conference on Empirical Methods in Natural Language Processing}, pages 3697--3711, Online and Punta Cana, Dominican Republic. Association for Computational Linguistics.

\bibitem[{Cheng et~al.(2024)Cheng, Lu, Gu, Ke, Liu, Dong, Wang, Tang, and Huang}]{cheng2024autodetect}
Jiale Cheng, Yida Lu, Xiaotao Gu, Pei Ke, Xiao Liu, Yuxiao Dong, Hongning Wang, Jie Tang, and Minlie Huang. 2024.
\newblock Autodetect: Towards a unified framework for automated weakness detection in large language models.
\newblock In \emph{Findings of the Association for Computational Linguistics: {EMNLP} 2024}, pages 6786--6803.

\bibitem[{Clark et~al.(2020)Clark, Tafjord, and Richardson}]{clark2020soft}
Peter Clark, Oyvind Tafjord, and Kyle Richardson. 2020.
\newblock Transformers as soft reasoners over language.
\newblock In \emph{Proceedings of the Twenty-Ninth International Joint Conference on Artificial Intelligence}, pages 3882--3890.

\bibitem[{Cobbe et~al.(2021)Cobbe, Kosaraju, Bavarian, Chen, Jun, Kaiser, Plappert, Tworek, Hilton, Nakano et~al.}]{cobbe2021gsm8k}
Karl Cobbe, Vineet Kosaraju, Mohammad Bavarian, Mark Chen, Heewoo Jun, Lukasz Kaiser, Matthias Plappert, Jerry Tworek, Jacob Hilton, Reiichiro Nakano, and 1 others. 2021.
\newblock Training verifiers to solve math word problems.
\newblock \emph{arXiv preprint arXiv:2110.14168}.

\bibitem[{Comanici et~al.(2025)Comanici, Bieber, Schaekermann, Pasupat, Sachdeva, Dhillon, Blistein, Ram, Zhang, Rosen et~al.}]{comanici2025gemini}
Gheorghe Comanici, Eric Bieber, Mike Schaekermann, Ice Pasupat, Noveen Sachdeva, Inderjit Dhillon, Marcel Blistein, Ori Ram, Dan Zhang, Evan Rosen, and 1 others. 2025.
\newblock Gemini 2.5: Pushing the frontier with advanced reasoning, multimodality, long context, and next generation agentic capabilities.
\newblock \emph{arXiv preprint arXiv:2507.06261}.

\bibitem[{Dasigi et~al.(2021)Dasigi, Lo, Beltagy, Cohan, Smith, and Gardner}]{dasigi-etal-2021-dataset}
Pradeep Dasigi, Kyle Lo, Iz~Beltagy, Arman Cohan, Noah~A. Smith, and Matt Gardner. 2021.
\newblock \href {https://doi.org/10.18653/v1/2021.naacl-main.365} {A dataset of information-seeking questions and answers anchored in research papers}.
\newblock In \emph{Proceedings of the 2021 Conference of the North American Chapter of the Association for Computational Linguistics: Human Language Technologies}, pages 4599--4610, Online. Association for Computational Linguistics.

\bibitem[{Dernoncourt and Lee(2017)}]{dernoncourt-lee-2017-pubmed}
Franck Dernoncourt and Ji~Young Lee. 2017.
\newblock \href {https://aclanthology.org/I17-2052/} {{P}ub{M}ed 200k {RCT}: a dataset for sequential sentence classification in medical abstracts}.
\newblock In \emph{Proceedings of the Eighth International Joint Conference on Natural Language Processing (Volume 2: Short Papers)}, pages 308--313, Taipei, Taiwan. Asian Federation of Natural Language Processing.

\bibitem[{Dinan et~al.(2019)Dinan, Roller, Shuster, Fan, Auli, and Weston}]{dinan2019wow}
Emily Dinan, Stephen Roller, Kurt Shuster, Angela Fan, Michael Auli, and Jason Weston. 2019.
\newblock Wizard of wikipedia: Knowledge-powered conversational agents.
\newblock In \emph{7th International Conference on Learning Representations}.

\bibitem[{Dong et~al.(2024)Dong, Jiang, Liu, Jin, Gu, Yang, and Li}]{dong2024contamination}
Yihong Dong, Xue Jiang, Huanyu Liu, Zhi Jin, Bin Gu, Mengfei Yang, and Ge~Li. 2024.
\newblock Generalization or memorization: Data contamination and trustworthy evaluation for large language models.
\newblock In \emph{Findings of the Association for Computational Linguistics, {ACL} 2024}, pages 12039--12050.

\bibitem[{Dusek et~al.(2020)Dusek, Novikova, and Rieser}]{dusek2020e2e}
Ondrej Dusek, Jekaterina Novikova, and Verena Rieser. 2020.
\newblock Evaluating the state-of-the-art of end-to-end natural language generation: The {E2E} {NLG} challenge.
\newblock \emph{Comput. Speech Lang.}, 59:123--156.

\bibitem[{Eidelman(2019)}]{BillSumEidelman_2019}
Vladimir Eidelman. 2019.
\newblock \href {https://doi.org/10.18653/v1/d19-5406} {Billsum: A corpus for automatic summarization of us legislation}.
\newblock In \emph{Proceedings of the 2nd Workshop on New Frontiers in Summarization}, page 48–56. Association for Computational Linguistics.

\bibitem[{Enevoldsen et~al.(2025)Enevoldsen, Chung, Kerboua, Kardos, Mathur, Stap, Gala, Siblini, Krzemi\'{n}ski, Winata, Sturua, Utpala, Ciancone, Schaeffer, Misra, Dhakal, Rystr\o~m, Solomatin, \c{C}a\u{g}atan, Kundu, Bernstorff, Xiao, Sukhlecha, Pahwa, Po\'{s}wiata, GV, Ashraf, Auras, Pl\"{u}ster, Harries, Magne, Mohr, Zhu, Gisserot-Boukhlef, Aarsen, Kostkan, Wojtasik, Lee, Suppa, Zhang, Rocca, Hamdy, Michail, Yang, Faysse, Vatolin, Thakur, Dey, Vasani, Chitale, Tedeschi, Tai, Snegirev, Hendriksen, G\"{u}nther, Xia, Shi, Lu, Clive, K, Anna, Wehrli, Tikhonova, Panchal, Abramov, Ostendorff, Liu, Clematide, Miranda, Fenogenova, Song, Bin~Safi, Li, Borghini, Cassano, Hansen, Hooker, Xiao, Adlakha, Weller, Reddy, and Muennighoff}]{ken2025mmteb}
Kenneth Enevoldsen, Isaac Chung, Imene Kerboua, M\'{a}rton Kardos, Ashwin Mathur, David Stap, Jay Gala, Wissam Siblini, Dominik Krzemi\'{n}ski, Genta Winata, Saba Sturua, Saiteja Utpala, Mathieu Ciancone, Marion Schaeffer, Diganta Misra, Shreeya Dhakal, Jonathan Rystr\o~m, Roman Solomatin, \"{O}mer \c{C}a\u{g}atan, and 63 others. 2025.
\newblock Mmteb: Massive multilingual text embedding benchmark.
\newblock In \emph{International Conference on Learning Representations}, pages 101715--101771.

\bibitem[{Fan et~al.(2019)Fan, Jernite, Perez, Grangier, Weston, and Auli}]{fan-etal-2019-eli5}
Angela Fan, Yacine Jernite, Ethan Perez, David Grangier, Jason Weston, and Michael Auli. 2019.
\newblock \href {https://doi.org/10.18653/v1/P19-1346} {{ELI}5: Long form question answering}.
\newblock In \emph{Proceedings of the 57th Annual Meeting of the Association for Computational Linguistics}, pages 3558--3567.

\bibitem[{Fansi~Tchango et~al.(2022)Fansi~Tchango, Goel, Wen, Martel, and Ghosn}]{NEURIPS2022_cae73a97}
Arsene Fansi~Tchango, Rishab Goel, Zhi Wen, Julien Martel, and Joumana Ghosn. 2022.
\newblock \href {https://proceedings.neurips.cc/paper_files/paper/2022/file/cae73a974390c0edd95ae7aeae09139c-Paper-Datasets_and_Benchmarks.pdf} {Ddxplus: A new dataset for automatic medical diagnosis}.
\newblock In \emph{Advances in Neural Information Processing Systems}, volume~35, pages 31306--31318. Curran Associates, Inc.

\bibitem[{Fowlkes and Mallows(1983)}]{Fowlkes1983fmi}
E.~B. Fowlkes and Colin~L. Mallows. 1983.
\newblock A method for comparing two hierarchical clusterings.
\newblock \emph{Journal of the American Statistical Association}, 78:553--569.

\bibitem[{Friedman and Dieng(2023)}]{fri2023vendiscore}
Dan Friedman and Adji~Bousso Dieng. 2023.
\newblock The vendi score: {A} diversity evaluation metric for machine learning.
\newblock \emph{Trans. Mach. Learn. Res.}

\bibitem[{Gao et~al.(2021)Gao, Yao, and Chen}]{gao2021simcse}
Tianyu Gao, Xingcheng Yao, and Danqi Chen. 2021.
\newblock Simcse: Simple contrastive learning of sentence embeddings.
\newblock In \emph{Proceedings of the 2021 Conference on Empirical Methods in Natural Language Processing}, pages 6894--6910.

\bibitem[{Geva et~al.(2021)Geva, Khashabi, Segal, Khot, Roth, and Berant}]{geva-etal-2021-aristotle}
Mor Geva, Daniel Khashabi, Elad Segal, Tushar Khot, Dan Roth, and Jonathan Berant. 2021.
\newblock \href {https://doi.org/10.1162/tacl_a_00370} {Did aristotle use a laptop? a question answering benchmark with implicit reasoning strategies}.
\newblock \emph{Transactions of the Association for Computational Linguistics}, 9:346--361.

\bibitem[{Gliwa et~al.(2019)Gliwa, Mochol, Biesek, and Wawer}]{Gliwa_2019}
Bogdan Gliwa, Iwona Mochol, Maciej Biesek, and Aleksander Wawer. 2019.
\newblock \href {https://doi.org/10.18653/v1/d19-5409} {Samsum corpus: A human-annotated dialogue dataset for abstractive summarization}.
\newblock In \emph{Proceedings of the 2nd Workshop on New Frontiers in Summarization}. Association for Computational Linguistics.

\bibitem[{Guha et~al.(2023)Guha, Nyarko, Ho, R\'{e}, Chilton, K, Chohlas-Wood, Peters, Waldon, Rockmore, Zambrano, Talisman, Hoque, Surani, Fagan, Sarfaty, Dickinson, Porat, Hegland, Wu, Nudell, Niklaus, Nay, Choi, Tobia, Hagan, Ma, Livermore, Rasumov-Rahe, Holzenberger, Kolt, Henderson, Rehaag, Goel, Gao, Williams, Gandhi, Zur, Iyer, and Li}]{NEURIPS2023_89e44582}
Neel Guha, Julian Nyarko, Daniel Ho, Christopher R\'{e}, Adam Chilton, Aditya K, Alex Chohlas-Wood, Austin Peters, Brandon Waldon, Daniel Rockmore, Diego Zambrano, Dmitry Talisman, Enam Hoque, Faiz Surani, Frank Fagan, Galit Sarfaty, Gregory Dickinson, Haggai Porat, Jason Hegland, and 21 others. 2023.
\newblock \href {https://proceedings.neurips.cc/paper_files/paper/2023/file/89e44582fd28ddfea1ea4dcb0ebbf4b0-Paper-Datasets_and_Benchmarks.pdf} {Legalbench: A collaboratively built benchmark for measuring legal reasoning in large language models}.
\newblock In \emph{Advances in Neural Information Processing Systems}, volume~36, pages 44123--44279. Curran Associates, Inc.

\bibitem[{Hendrycks et~al.(2021{\natexlab{a}})Hendrycks, Basart, Kadavath, Mazeika, Arora, Guo, Burns, Puranik, He, Song, and Steinhardt}]{hendrycks2021measuring}
Dan Hendrycks, Steven Basart, Saurav Kadavath, Mantas Mazeika, Akul Arora, Ethan Guo, Collin Burns, Samir Puranik, Horace He, Dawn Song, and Jacob Steinhardt. 2021{\natexlab{a}}.
\newblock \href {https://openreview.net/forum?id=sD93GOzH3i5} {Measuring coding challenge competence with {APPS}}.
\newblock In \emph{Thirty-fifth Conference on Neural Information Processing Systems Datasets and Benchmarks Track (Round 2)}.

\bibitem[{Hendrycks et~al.(2021{\natexlab{b}})Hendrycks, Burns, Basart, Zou, Mazeika, Song, and Steinhardt}]{hen2021mmlu}
Dan Hendrycks, Collin Burns, Steven Basart, Andy Zou, Mantas Mazeika, Dawn Song, and Jacob Steinhardt. 2021{\natexlab{b}}.
\newblock Measuring massive multitask language understanding.
\newblock In \emph{9th International Conference on Learning Representations}.

\bibitem[{Hendrycks et~al.(2021{\natexlab{c}})Hendrycks, Burns, Kadavath, Arora, Basart, Tang, Song, and Steinhardt}]{hen2021math}
Dan Hendrycks, Collin Burns, Saurav Kadavath, Akul Arora, Steven Basart, Eric Tang, Dawn Song, and Jacob Steinhardt. 2021{\natexlab{c}}.
\newblock Measuring mathematical problem solving with the {MATH} dataset.
\newblock In \emph{Proceedings of the Neural Information Processing Systems Track on Datasets and Benchmarks}.

\bibitem[{Hermann et~al.(2015)Hermann, Kocisk{\'{y}}, Grefenstette, Espeholt, Kay, Suleyman, and Blunsom}]{hermann2015cnndm}
Karl~Moritz Hermann, Tom{\'{a}}s Kocisk{\'{y}}, Edward Grefenstette, Lasse Espeholt, Will Kay, Mustafa Suleyman, and Phil Blunsom. 2015.
\newblock Teaching machines to read and comprehend.
\newblock In \emph{Advances in Neural Information Processing Systems}, pages 1693--1701.

\bibitem[{Huang et~al.(2019)Huang, Le~Bras, Bhagavatula, and Choi}]{huang-etal-2019-cosmos}
Lifu Huang, Ronan Le~Bras, Chandra Bhagavatula, and Yejin Choi. 2019.
\newblock \href {https://doi.org/10.18653/v1/D19-1243} {Cosmos {QA}: Machine reading comprehension with contextual commonsense reasoning}.
\newblock In \emph{Proceedings of the 2019 Conference on Empirical Methods in Natural Language Processing and the 9th International Joint Conference on Natural Language Processing (EMNLP-IJCNLP)}, pages 2391--2401.

\bibitem[{Huang et~al.(2024)Huang, Vishnubhotla, and Rudzicz}]{huang2024gptwritingpromptsdatasetcomparativeanalysis}
Xi~Yu Huang, Krishnapriya Vishnubhotla, and Frank Rudzicz. 2024.
\newblock \href {https://arxiv.org/abs/2406.16767} {The gpt-writingprompts dataset: A comparative analysis of character portrayal in short stories}.
\newblock \emph{Preprint}, arXiv:2406.16767.

\bibitem[{Huang et~al.(2023)Huang, Bai, Zhu, Zhang, Zhang, Su, Liu, Lv, Zhang, Lei, Fu, Sun, and He}]{huang2023ceval}
Yuzhen Huang, Yuzhuo Bai, Zhihao Zhu, Junlei Zhang, Jinghan Zhang, Tangjun Su, Junteng Liu, Chuancheng Lv, Yikai Zhang, Jiayi Lei, Yao Fu, Maosong Sun, and Junxian He. 2023.
\newblock C-eval: {A} multi-level multi-discipline chinese evaluation suite for foundation models.
\newblock In \emph{Advances in Neural Information Processing Systems}.

\bibitem[{Jain et~al.(2025)Jain, Han, Gu, Li, Yan, Zhang, Wang, Solar{-}Lezama, Sen, and Stoica}]{jain2025livecodebench}
Naman Jain, King Han, Alex Gu, Wen{-}Ding Li, Fanjia Yan, Tianjun Zhang, Sida Wang, Armando Solar{-}Lezama, Koushik Sen, and Ion Stoica. 2025.
\newblock Livecodebench: Holistic and contamination free evaluation of large language models for code.
\newblock In \emph{The Thirteenth International Conference on Learning Representations}.

\bibitem[{Jiang et~al.(2024)Jiang, Wang, Zeng, Zhong, Li, Mi, Shang, Jiang, Liu, and Wang}]{jiang2024followbench}
Yuxin Jiang, Yufei Wang, Xingshan Zeng, Wanjun Zhong, Liangyou Li, Fei Mi, Lifeng Shang, Xin Jiang, Qun Liu, and Wei Wang. 2024.
\newblock Followbench: {A} multi-level fine-grained constraints following benchmark for large language models.
\newblock In \emph{Proceedings of the 62nd Annual Meeting of the Association for Computational Linguistics (Volume 1: Long Papers)}, pages 4667--4688.

\bibitem[{Jimenez et~al.(2024)Jimenez, Yang, Wettig, Yao, Pei, Press, and Narasimhan}]{jim2024swebench}
Carlos~E. Jimenez, John Yang, Alexander Wettig, Shunyu Yao, Kexin Pei, Ofir Press, and Karthik~R. Narasimhan. 2024.
\newblock Swe-bench: Can language models resolve real-world github issues?
\newblock In \emph{The Twelfth International Conference on Learning Representations}.

\bibitem[{Kang et~al.(2018)Kang, Ammar, Dalvi, van Zuylen, Kohlmeier, Hovy, and Schwartz}]{kang-etal-2018-dataset}
Dongyeop Kang, Waleed Ammar, Bhavana Dalvi, Madeleine van Zuylen, Sebastian Kohlmeier, Eduard Hovy, and Roy Schwartz. 2018.
\newblock \href {https://doi.org/10.18653/v1/N18-1149} {A dataset of peer reviews ({P}eer{R}ead): Collection, insights and {NLP} applications}.
\newblock In \emph{Proceedings of the 2018 Conference of the North {A}merican Chapter of the Association for Computational Linguistics: Human Language Technologies, Volume 1 (Long Papers)}, pages 1647--1661, New Orleans, Louisiana. Association for Computational Linguistics.

\bibitem[{Ke et~al.(2024)Ke, Wen, Feng, Liu, Lei, Cheng, Wang, Zeng, Dong, Wang, Tang, and Huang}]{ke2024critiquellm}
Pei Ke, Bosi Wen, Andrew Feng, Xiao Liu, Xuanyu Lei, Jiale Cheng, Shengyuan Wang, Aohan Zeng, Yuxiao Dong, Hongning Wang, Jie Tang, and Minlie Huang. 2024.
\newblock Critiquellm: Towards an informative critique generation model for evaluation of large language model generation.
\newblock In \emph{Proceedings of the 62nd Annual Meeting of the Association for Computational Linguistics (Volume 1: Long Papers)}, pages 13034--13054.

\bibitem[{Klimt and Yang(2004)}]{DBLP:conf/ecml/KlimtY04}
Bryan Klimt and Yiming Yang. 2004.
\newblock \href {https://doi.org/10.1007/978-3-540-30115-8\_22} {The enron corpus: {A} new dataset for email classification research}.
\newblock In \emph{Machine Learning: {ECML} 2004, 15th European Conference on Machine Learning, Pisa, Italy, September 20-24, 2004, Proceedings}, Lecture Notes in Computer Science, pages 217--226. Springer.

\bibitem[{Konietschke and Pauly(2014)}]{frank2014paired}
Frank Konietschke and Markus Pauly. 2014.
\newblock Bootstrapping and permuting paired t-test type statistics.
\newblock \emph{Stat. Comput.}, 24(3):283--296.

\bibitem[{Koupaee and Wang(2018)}]{koupaee2018wikihowlargescaletext}
Mahnaz Koupaee and William~Yang Wang. 2018.
\newblock \href {https://arxiv.org/abs/1810.09305} {Wikihow: A large scale text summarization dataset}.
\newblock \emph{Preprint}, arXiv:1810.09305.

\bibitem[{Kryscinski et~al.(2022)Kryscinski, Rajani, Agarwal, Xiong, and Radev}]{kryscinski-etal-2022-booksum}
Wojciech Kryscinski, Nazneen Rajani, Divyansh Agarwal, Caiming Xiong, and Dragomir Radev. 2022.
\newblock \href {https://doi.org/10.18653/v1/2022.findings-emnlp.488} {{BOOKSUM}: A collection of datasets for long-form narrative summarization}.
\newblock In \emph{Findings of the Association for Computational Linguistics: EMNLP 2022}, pages 6536--6558.

\bibitem[{Kurtic et~al.(2024)Kurtic, Moeini, and Alistarh}]{kur2024mathador}
Eldar Kurtic, Amir Moeini, and Dan Alistarh. 2024.
\newblock Mathador-lm: {A} dynamic benchmark for mathematical reasoning on large language models.
\newblock In \emph{Proceedings of the 2024 Conference on Empirical Methods in Natural Language Processing}, pages 17020--17027.

\bibitem[{Kwiatkowski et~al.(2019)Kwiatkowski, Palomaki, Redfield, Collins, Parikh, Alberti, Epstein, Polosukhin, Devlin, Lee et~al.}]{NaturalQuestionskwiatkowski2019natural}
Tom Kwiatkowski, Jennimaria Palomaki, Olivia Redfield, Michael Collins, Ankur Parikh, Chris Alberti, Danielle Epstein, Illia Polosukhin, Jacob Devlin, Kenton Lee, and 1 others. 2019.
\newblock Natural questions: A benchmark for question answering research.
\newblock \emph{Transactions of the Association for Computational Linguistics}, 7:452--466.

\bibitem[{Lai et~al.(2017)Lai, Xie, Liu, Yang, and Hovy}]{lai-etal-2017-race}
Guokun Lai, Qizhe Xie, Hanxiao Liu, Yiming Yang, and Eduard Hovy. 2017.
\newblock \href {https://doi.org/10.18653/v1/D17-1082} {{RACE}: Large-scale {R}e{A}ding comprehension dataset from examinations}.
\newblock In \emph{Proceedings of the 2017 Conference on Empirical Methods in Natural Language Processing}, pages 785--794.

\bibitem[{Lai et~al.(2023)Lai, Li, Wang, Zhang, Zhong, Zettlemoyer, Yih, Fried, Wang, and Yu}]{pmlr-v202-lai23b}
Yuhang Lai, Chengxi Li, Yiming Wang, Tianyi Zhang, Ruiqi Zhong, Luke Zettlemoyer, Wen-Tau Yih, Daniel Fried, Sida Wang, and Tao Yu. 2023.
\newblock \href {https://proceedings.mlr.press/v202/lai23b.html} {{DS}-1000: A natural and reliable benchmark for data science code generation}.
\newblock In \emph{Proceedings of the 40th International Conference on Machine Learning}, volume 202 of \emph{Proceedings of Machine Learning Research}, pages 18319--18345. PMLR.

\bibitem[{Li et~al.(2023)Li, Hui, Qu, Yang, Li, Li, Wang, Qin, Geng, Huo, Zhou, Chenhao, Li, Chang, Huang, Cheng, and Li}]{NEURIPS2023_83fc8fab}
Jinyang Li, Binyuan Hui, Ge~Qu, Jiaxi Yang, Binhua Li, Bowen Li, Bailin Wang, Bowen Qin, Ruiying Geng, Nan Huo, Xuanhe Zhou, Ma~Chenhao, Guoliang Li, Kevin Chang, Fei Huang, Reynold Cheng, and Yongbin Li. 2023.
\newblock \href {https://proceedings.neurips.cc/paper_files/paper/2023/file/83fc8fab1710363050bbd1d4b8cc0021-Paper-Datasets_and_Benchmarks.pdf} {Can llm already serve as a database interface? a big bench for large-scale database grounded text-to-sqls}.
\newblock In \emph{Advances in Neural Information Processing Systems}, volume~36, pages 42330--42357. Curran Associates, Inc.

\bibitem[{Li et~al.(2016)Li, Galley, Brockett, Gao, and Dolan}]{li2016diversity}
Jiwei Li, Michel Galley, Chris Brockett, Jianfeng Gao, and Bill Dolan. 2016.
\newblock A diversity-promoting objective function for neural conversation models.
\newblock In \emph{The 2016 Conference of the North American Chapter of the Association for Computational Linguistics: Human Language Technologies}, pages 110--119.

\bibitem[{Lin et~al.(2022)Lin, Hilton, and Evans}]{lin-etal-2022-truthfulqa}
Stephanie Lin, Jacob Hilton, and Owain Evans. 2022.
\newblock \href {https://doi.org/10.18653/v1/2022.acl-long.229} {{T}ruthful{QA}: Measuring how models mimic human falsehoods}.
\newblock In \emph{Proceedings of the 60th Annual Meeting of the Association for Computational Linguistics (Volume 1: Long Papers)}, pages 3214--3252, Dublin, Ireland. Association for Computational Linguistics.

\bibitem[{Liu et~al.(2025)Liu, Mei, Lin, Xue, Wang, Xu, Wu, Zhang, Lin, Dong et~al.}]{liu2025deepseekv32}
Aixin Liu, Aoxue Mei, Bangcai Lin, Bing Xue, Bingxuan Wang, Bingzheng Xu, Bochao Wu, Bowei Zhang, Chaofan Lin, Chen Dong, and 1 others. 2025.
\newblock Deepseek-v3.2: Pushing the frontier of open large language models.
\newblock \emph{arXiv preprint arXiv:2512.02556}.

\bibitem[{Liu et~al.(2016)Liu, Lowe, Serban, Noseworthy, Charlin, and Pineau}]{liu2016hownot}
Chia-Wei Liu, Ryan Lowe, Iulian Serban, Mike Noseworthy, Laurent Charlin, and Joelle Pineau. 2016.
\newblock How {NOT} to evaluate your dialogue system: An empirical study of unsupervised evaluation metrics for dialogue response generation.
\newblock In \emph{Proceedings of the 2016 Conference on Empirical Methods in Natural Language Processing}, pages 2122--2132.

\bibitem[{Liu et~al.(2020)Liu, Cui, Liu, Huang, Wang, and Zhang}]{ijcai2020p501}
Jian Liu, Leyang Cui, Hanmeng Liu, Dandan Huang, Yile Wang, and Yue Zhang. 2020.
\newblock \href {https://doi.org/10.24963/ijcai.2020/501} {Logiqa: A challenge dataset for machine reading comprehension with logical reasoning}.
\newblock In \emph{Proceedings of the Twenty-Ninth International Joint Conference on Artificial Intelligence, {IJCAI-20}}, pages 3622--3628. International Joint Conferences on Artificial Intelligence Organization.

\bibitem[{Liu et~al.(2021)Liu, Zheng, Demasi, Sabour, Li, Yu, Jiang, and Huang}]{liu-etal-2021-towards}
Siyang Liu, Chujie Zheng, Orianna Demasi, Sahand Sabour, Yu~Li, Zhou Yu, Yong Jiang, and Minlie Huang. 2021.
\newblock \href {https://doi.org/10.18653/v1/2021.acl-long.269} {Towards emotional support dialog systems}.
\newblock In \emph{Proceedings of the 59th Annual Meeting of the Association for Computational Linguistics and the 11th International Joint Conference on Natural Language Processing (Volume 1: Long Papers)}, pages 3469--3483.

\bibitem[{Liu et~al.(2024{\natexlab{a}})Liu, Lei, Wang, Huang, Feng, Wen, Cheng, Ke, Xu, Tam, Zhang, Sun, Gu, Wang, Zhang, Huang, Dong, and Tang}]{liu2024alignbench}
Xiao Liu, Xuanyu Lei, Shengyuan Wang, Yue Huang, Andrew Feng, Bosi Wen, Jiale Cheng, Pei Ke, Yifan Xu, Weng~Lam Tam, Xiaohan Zhang, Lichao Sun, Xiaotao Gu, Hongning Wang, Jing Zhang, Minlie Huang, Yuxiao Dong, and Jie Tang. 2024{\natexlab{a}}.
\newblock Alignbench: Benchmarking chinese alignment of large language models.
\newblock In \emph{Proceedings of the 62nd Annual Meeting of the Association for Computational Linguistics (Volume 1: Long Papers)}, pages 11621--11640.

\bibitem[{Liu et~al.(2024{\natexlab{b}})Liu, Yu, Zhang, Xu, Lei, Lai, Gu, Ding, Men, Yang, Zhang, Deng, Zeng, Du, Zhang, Shen, Zhang, Su, Sun, Huang, Dong, and Tang}]{liu2024agentbench}
Xiao Liu, Hao Yu, Hanchen Zhang, Yifan Xu, Xuanyu Lei, Hanyu Lai, Yu~Gu, Hangliang Ding, Kaiwen Men, Kejuan Yang, Shudan Zhang, Xiang Deng, Aohan Zeng, Zhengxiao Du, Chenhui Zhang, Sheng Shen, Tianjun Zhang, Yu~Su, Huan Sun, and 3 others. 2024{\natexlab{b}}.
\newblock Agentbench: Evaluating llms as agents.
\newblock In \emph{The Twelfth International Conference on Learning Representations}.

\bibitem[{Luan et~al.(2018)Luan, He, Ostendorf, and Hajishirzi}]{luan-etal-2018-multi}
Yi~Luan, Luheng He, Mari Ostendorf, and Hannaneh Hajishirzi. 2018.
\newblock \href {https://doi.org/10.18653/v1/D18-1360} {Multi-task identification of entities, relations, and coreference for scientific knowledge graph construction}.
\newblock In \emph{Proceedings of the 2018 Conference on Empirical Methods in Natural Language Processing}, pages 3219--3232, Brussels, Belgium. Association for Computational Linguistics.

\bibitem[{Ma et~al.(2019)Ma, Wei, Bojar, and Graham}]{ma2019wmt19}
Qingsong Ma, Johnny Wei, Ondrej Bojar, and Yvette Graham. 2019.
\newblock Results of the {WMT19} metrics shared task: Segment-level and strong {MT} systems pose big challenges.
\newblock In \emph{Proceedings of the Fourth Conference on Machine Translation}, pages 62--90.

\bibitem[{MAA(2024)}]{aime24}
MAA. 2024.
\newblock American invitational mathematics examination-aime 2024.

\bibitem[{Macina et~al.(2023)Macina, Daheim, Chowdhury, Sinha, Kapur, Gurevych, and Sachan}]{macina-etal-2023-mathdial}
Jakub Macina, Nico Daheim, Sankalan Chowdhury, Tanmay Sinha, Manu Kapur, Iryna Gurevych, and Mrinmaya Sachan. 2023.
\newblock \href {https://doi.org/10.18653/v1/2023.findings-emnlp.372} {{M}ath{D}ial: A dialogue tutoring dataset with rich pedagogical properties grounded in math reasoning problems}.
\newblock In \emph{Findings of the Association for Computational Linguistics: EMNLP 2023}, pages 5602--5621, Singapore. Association for Computational Linguistics.

\bibitem[{Maia et~al.(2018)Maia, Handschuh, Freitas, Davis, McDermott, Zarrouk, and Balahur}]{DBLP:conf/www/MaiaHFDMZB18}
Macedo Maia, Siegfried Handschuh, Andr{\'{e}} Freitas, Brian Davis, Ross McDermott, Manel Zarrouk, and Alexandra Balahur. 2018.
\newblock \href {https://doi.org/10.1145/3184558.3192301} {Www'18 open challenge: Financial opinion mining and question answering}.
\newblock In \emph{Companion of the The Web Conference 2018 on The Web Conference 2018, {WWW} 2018, Lyon , France, April 23-27, 2018}, pages 1941--1942. {ACM}.

\bibitem[{Malaviya et~al.(2024)Malaviya, Lee, Chen, Sieber, Yatskar, and Roth}]{malaviya-etal-2024-expertqa}
Chaitanya Malaviya, Subin Lee, Sihao Chen, Elizabeth Sieber, Mark Yatskar, and Dan Roth. 2024.
\newblock \href {https://doi.org/10.18653/v1/2024.naacl-long.167} {{E}xpert{QA}: Expert-curated questions and attributed answers}.
\newblock In \emph{Proceedings of the 2024 Conference of the North American Chapter of the Association for Computational Linguistics: Human Language Technologies (Volume 1: Long Papers)}, pages 3025--3045, Mexico City, Mexico. Association for Computational Linguistics.

\bibitem[{Malo et~al.(2014)Malo, Sinha, Korhonen, Wallenius, and Takala}]{5c1eb095827f4b23bad279e460391bf0}
Pekka Malo, Ankur Sinha, Pekka Korhonen, Jyrki Wallenius, and Pyry Takala. 2014.
\newblock \href {https://doi.org/10.1002/asi.23062} {Good debt or bad debt: Detecting semantic orientations in economic texts}.
\newblock \emph{Journal of the American Society for Information Science and Technology}, 65(4):782--796.

\bibitem[{Mao et~al.(2025)Mao, Cheng, Cai, Yan, Wang, and Shi}]{mao2025deepwriterfactgroundedmultimodalwriting}
Song Mao, Lejun Cheng, Pinlong Cai, Guohang Yan, Ding Wang, and Botian Shi. 2025.
\newblock \href {https://arxiv.org/abs/2507.14189} {Deepwriter: A fact-grounded multimodal writing assistant based on offline knowledge base}.
\newblock \emph{Preprint}, arXiv:2507.14189.

\bibitem[{Mirzadeh et~al.(2025)Mirzadeh, Alizadeh, Shahrokhi, Tuzel, Bengio, and Farajtabar}]{mirza2025gsmsym}
Iman Mirzadeh, Keivan Alizadeh, Hooman Shahrokhi, Oncel Tuzel, Samy Bengio, and Mehrdad Farajtabar. 2025.
\newblock Gsm-symbolic: Understanding the limitations of mathematical reasoning in large language models.
\newblock In \emph{The Thirteenth International Conference on Learning Representations}.

\bibitem[{Moosavi et~al.(2021)Moosavi, R{\"u}ckl{\'e}, Roth, and Gurevych}]{moosavi2021scigen}
Nafise~Sadat Moosavi, Andreas R{\"u}ckl{\'e}, Dan Roth, and Iryna Gurevych. 2021.
\newblock \href {https://openreview.net/forum?id=Jul-uX7EV_I} {Scigen: a dataset for reasoning-aware text generation from scientific tables}.
\newblock In \emph{Thirty-fifth Conference on Neural Information Processing Systems Datasets and Benchmarks Track (Round 2)}.

\bibitem[{Mostafazadeh et~al.(2016)Mostafazadeh, Chambers, He, Parikh, Batra, Vanderwende, Kohli, and Allen}]{mostafazadeh2016corpus}
Nasrin Mostafazadeh, Nathanael Chambers, Xiaodong He, Devi Parikh, Dhruv Batra, Lucy Vanderwende, Pushmeet Kohli, and James Allen. 2016.
\newblock A corpus and cloze evaluation for deeper understanding of commonsense stories.
\newblock In \emph{Proceedings of the 2016 Conference of the North American Chapter of the Association for Computational Linguistics: Human Language Technologies}, pages 839--849.

\bibitem[{Novikova et~al.(2017)Novikova, Du{\v{s}}ek, and Rieser}]{novikova-etal-2017-e2e}
Jekaterina Novikova, Ond{\v{r}}ej Du{\v{s}}ek, and Verena Rieser. 2017.
\newblock \href {https://doi.org/10.18653/v1/W17-5525} {The {E}2{E} dataset: New challenges for end-to-end generation}.
\newblock In \emph{Proceedings of the 18th Annual {SIG}dial Meeting on Discourse and Dialogue}, pages 201--206.

\bibitem[{Papineni et~al.(2002)Papineni, Roukos, Ward, and Zhu}]{papi2002bleu}
Kishore Papineni, Salim Roukos, Todd Ward, and Wei{-}Jing Zhu. 2002.
\newblock Bleu: a method for automatic evaluation of machine translation.
\newblock In \emph{Proceedings of the 40th Annual Meeting of the Association for Computational Linguistics}, pages 311--318.

\bibitem[{Pedregosa et~al.(2011)Pedregosa, Varoquaux, Gramfort, Michel, Thirion, Grisel, Blondel, Prettenhofer, Weiss, Dubourg, VanderPlas, Passos, Cournapeau, Brucher, Perrot, and Duchesnay}]{fab2011sklearn}
Fabian Pedregosa, Ga{\"{e}}l Varoquaux, Alexandre Gramfort, Vincent Michel, Bertrand Thirion, Olivier Grisel, Mathieu Blondel, Peter Prettenhofer, Ron Weiss, Vincent Dubourg, Jake VanderPlas, Alexandre Passos, David Cournapeau, Matthieu Brucher, Matthieu Perrot, and Edouard Duchesnay. 2011.
\newblock Scikit-learn: Machine learning in python.
\newblock \emph{J. Mach. Learn. Res.}, 12:2825--2830.

\bibitem[{Qian et~al.(2024)Qian, Wan, Tang, Wang, Zhang, Chen, and Yu}]{qian2024varbench}
Kun Qian, Shunji Wan, Claudia Tang, Youzhi Wang, Xuanming Zhang, Maximillian Chen, and Zhou Yu. 2024.
\newblock Varbench: Robust language model benchmarking through dynamic variable perturbation.
\newblock In \emph{Findings of the Association for Computational Linguistics: {EMNLP} 2024}, pages 16131--16161.

\bibitem[{Qin et~al.(2024)Qin, Song, Hu, Yao, Cho, Wang, Wu, Liu, Liu, and Yu}]{qin2024infobench}
Yiwei Qin, Kaiqiang Song, Yebowen Hu, Wenlin Yao, Sangwoo Cho, Xiaoyang Wang, Xuansheng Wu, Fei Liu, Pengfei Liu, and Dong Yu. 2024.
\newblock Infobench: Evaluating instruction following ability in large language models.
\newblock In \emph{Findings of the Association for Computational Linguistics, {ACL} 2024}, pages 13025--13048.

\bibitem[{Quirk et~al.(2015)Quirk, Mooney, and Galley}]{quirk-etal-2015-language}
Chris Quirk, Raymond Mooney, and Michel Galley. 2015.
\newblock \href {https://doi.org/10.3115/v1/P15-1085} {Language to code: Learning semantic parsers for if-this-then-that recipes}.
\newblock In \emph{Proceedings of the 53rd Annual Meeting of the Association for Computational Linguistics and the 7th International Joint Conference on Natural Language Processing (Volume 1: Long Papers)}, pages 878--888, Beijing, China. Association for Computational Linguistics.

\bibitem[{Rajpurkar et~al.(2016)Rajpurkar, Zhang, Lopyrev, and Liang}]{raj2016squad}
Pranav Rajpurkar, Jian Zhang, Konstantin Lopyrev, and Percy Liang. 2016.
\newblock Squad: 100, 000+ questions for machine comprehension of text.
\newblock In \emph{Proceedings of the 2016 Conference on Empirical Methods in Natural Language Processing}, pages 2383--2392.

\bibitem[{Rashkin et~al.(2019)Rashkin, Smith, Li, and Boureau}]{rashkin-etal-2019-towards}
Hannah Rashkin, Eric~Michael Smith, Margaret Li, and Y-Lan Boureau. 2019.
\newblock \href {https://doi.org/10.18653/v1/P19-1534} {Towards empathetic open-domain conversation models: A new benchmark and dataset}.
\newblock In \emph{Proceedings of the 57th Annual Meeting of the Association for Computational Linguistics}, pages 5370--5381.

\bibitem[{Rastogi et~al.(2020)Rastogi, Zang, Sunkara, Gupta, and Khaitan}]{Rastogi_Zang_Sunkara_Gupta_Khaitan_2020}
Abhinav Rastogi, Xiaoxue Zang, Srinivas Sunkara, Raghav Gupta, and Pranav Khaitan. 2020.
\newblock \href {https://doi.org/10.1609/aaai.v34i05.6394} {Towards scalable multi-domain conversational agents: The schema-guided dialogue dataset}.
\newblock \emph{Proceedings of the AAAI Conference on Artificial Intelligence}, 34(05):8689–8696.

\bibitem[{Sannigrahi et~al.(2023)Sannigrahi, van Genabith, and Espa{\~{n}}a{-}Bonet}]{san2023sentemb}
Sonal Sannigrahi, Josef van Genabith, and Cristina Espa{\~{n}}a{-}Bonet. 2023.
\newblock Are the best multilingual document embeddings simply based on sentence embeddings?
\newblock In \emph{Findings of the Association for Computational Linguistics: {EACL} 2023}, pages 2261--2271.

\bibitem[{Sap et~al.(2019)Sap, Rashkin, Chen, Bras, and Choi}]{sap2019iqa}
Maarten Sap, Hannah Rashkin, Derek Chen, Ronan~Le Bras, and Yejin Choi. 2019.
\newblock Social iqa: Commonsense reasoning about social interactions.
\newblock In \emph{Proceedings of the 2019 Conference on Empirical Methods in Natural Language Processing and the 9th International Joint Conference on Natural Language Processing}, pages 4462--4472.

\bibitem[{Shao et~al.(2025)Shao, Luo, Lu, Ren, Hu, Ye, Gou, Ma, and Zhang}]{shao2025deepseekmathv2}
Zhihong Shao, Yuxiang Luo, Chengda Lu, ZZ~Ren, Jiewen Hu, Tian Ye, Zhibin Gou, Shirong Ma, and Xiaokang Zhang. 2025.
\newblock Deepseekmath-v2: Towards self-verifiable mathematical reasoning.
\newblock \emph{arXiv preprint arXiv:2511.22570}.

\bibitem[{Sharma et~al.(2019)Sharma, Li, and Wang}]{sharma-etal-2019-bigpatent}
Eva Sharma, Chen Li, and Lu~Wang. 2019.
\newblock \href {https://doi.org/10.18653/v1/P19-1212} {{BIGPATENT}: A large-scale dataset for abstractive and coherent summarization}.
\newblock In \emph{Proceedings of the 57th Annual Meeting of the Association for Computational Linguistics}, pages 2204--2213, Florence, Italy. Association for Computational Linguistics.

\bibitem[{Socher et~al.(2013)Socher, Perelygin, Wu, Chuang, Manning, Ng, and Potts}]{socher2013sst5}
Richard Socher, Alex Perelygin, Jean Wu, Jason Chuang, Christopher~D. Manning, Andrew~Y. Ng, and Christopher Potts. 2013.
\newblock Recursive deep models for semantic compositionality over a sentiment treebank.
\newblock In \emph{Proceedings of the 2013 Conference on Empirical Methods in Natural Language Processing}, pages 1631--1642.

\bibitem[{Stranisci et~al.(2023)Stranisci, Damiano, Mensa, Patti, Radicioni, and Caselli}]{stranisci-etal-2023-wikibio}
Marco~Antonio Stranisci, Rossana Damiano, Enrico Mensa, Viviana Patti, Daniele Radicioni, and Tommaso Caselli. 2023.
\newblock \href {https://doi.org/10.18653/v1/2023.acl-long.691} {{W}iki{B}io: a semantic resource for the intersectional analysis of biographical events}.
\newblock In \emph{Proceedings of the 61st Annual Meeting of the Association for Computational Linguistics (Volume 1: Long Papers)}, pages 12370--12384.

\bibitem[{Strehl and Ghosh(2002)}]{strehl2002nmi}
Alexander Strehl and Joydeep Ghosh. 2002.
\newblock Cluster ensembles --- {A} knowledge reuse framework for combining multiple partitions.
\newblock \emph{J. Mach. Learn. Res.}, 3:583--617.

\bibitem[{Sun et~al.(2024)Sun, Han, Zhao, Ma, Shen, Chen, Chen, and Yu}]{Sun_Han_Zhao_Ma_Shen_Chen_Chen_Yu_2024}
Liangtai Sun, Yang Han, Zihan Zhao, Da~Ma, Zhennan Shen, Baocai Chen, Lu~Chen, and Kai Yu. 2024.
\newblock \href {https://doi.org/10.1609/aaai.v38i17.29872} {Scieval: A multi-level large language model evaluation benchmark for scientific research}.
\newblock \emph{Proceedings of the AAAI Conference on Artificial Intelligence}, 38(17):19053–19061.

\bibitem[{Talmor et~al.(2019)Talmor, Herzig, Lourie, and Berant}]{talmor-etal-2019-commonsenseqa}
Alon Talmor, Jonathan Herzig, Nicholas Lourie, and Jonathan Berant. 2019.
\newblock \href {https://doi.org/10.18653/v1/N19-1421} {{C}ommonsense{QA}: A question answering challenge targeting commonsense knowledge}.
\newblock In \emph{Proceedings of the 2019 Conference of the North American Chapter of the Association for Computational Linguistics: Human Language Technologies, Volume 1 (Long and Short Papers)}, pages 4149--4158.

\bibitem[{Trischler et~al.(2017)Trischler, Wang, Yuan, Harris, Sordoni, Bachman, and Suleman}]{trischler-etal-2017-newsqa}
Adam Trischler, Tong Wang, Xingdi Yuan, Justin Harris, Alessandro Sordoni, Philip Bachman, and Kaheer Suleman. 2017.
\newblock \href {https://doi.org/10.18653/v1/W17-2623} {{N}ews{QA}: A machine comprehension dataset}.
\newblock In \emph{Proceedings of the 2nd Workshop on Representation Learning for {NLP}}, pages 191--200.

\bibitem[{Tu et~al.(2024)Tu, Fan, Tian, Shen, Shang, Gao, and Yan}]{tu2024charactereval}
Quan Tu, Shilong Fan, Zihang Tian, Tianhao Shen, Shuo Shang, Xin Gao, and Rui Yan. 2024.
\newblock Charactereval: {A} chinese benchmark for role-playing conversational agent evaluation.
\newblock In \emph{Proceedings of the 62nd Annual Meeting of the Association for Computational Linguistics (Volume 1: Long Papers)}, pages 11836--11850.

\bibitem[{Wang et~al.(2024{\natexlab{a}})Wang, Peng, Que, Liu, Zhou, Wu, Guo, Gan, Ni, Yang, Zhang, Zhang, Ouyang, Xu, Huang, Fu, and Peng}]{wang-etal-2024-rolellm}
Noah Wang, Z.y. Peng, Haoran Que, Jiaheng Liu, Wangchunshu Zhou, Yuhan Wu, Hongcheng Guo, Ruitong Gan, Zehao Ni, Jian Yang, Man Zhang, Zhaoxiang Zhang, Wanli Ouyang, Ke~Xu, Wenhao Huang, Jie Fu, and Junran Peng. 2024{\natexlab{a}}.
\newblock \href {https://doi.org/10.18653/v1/2024.findings-acl.878} {{R}ole{LLM}: Benchmarking, eliciting, and enhancing role-playing abilities of large language models}.
\newblock In \emph{Findings of the Association for Computational Linguistics: ACL 2024}, pages 14743--14777.

\bibitem[{Wang et~al.(2025)Wang, Long, Fan, Huang, and Wei}]{wang2025selfevolving}
Siyuan Wang, Zhuohan Long, Zhihao Fan, Xuanjing Huang, and Zhongyu Wei. 2025.
\newblock Benchmark self-evolving: {A} multi-agent framework for dynamic {LLM} evaluation.
\newblock In \emph{Proceedings of the 31st International Conference on Computational Linguistics}, pages 3310--3328.

\bibitem[{Wang et~al.(2023)Wang, Scardigli, Tang, Chen, Levkin, Chen, Ball, Woodside, Zhang, and Hendrycks}]{wang-etal-2023-maud}
Steven Wang, Antoine Scardigli, Leonard Tang, Wei Chen, Dmitry Levkin, Anya Chen, Spencer Ball, Thomas Woodside, Oliver Zhang, and Dan Hendrycks. 2023.
\newblock \href {https://doi.org/10.18653/v1/2023.emnlp-main.1019} {{MAUD}: An expert-annotated legal {NLP} dataset for merger agreement understanding}.
\newblock In \emph{Proceedings of the 2023 Conference on Empirical Methods in Natural Language Processing}, pages 16369--16382, Singapore. Association for Computational Linguistics.

\bibitem[{Wang et~al.(2024{\natexlab{b}})Wang, Hu, Lu, Zhu, Zhang, Subramaniam, Loomba, Zhang, Sun, and Wang}]{wang2024scibenchevaluatingcollegelevelscientific}
Xiaoxuan Wang, Ziniu Hu, Pan Lu, Yanqiao Zhu, Jieyu Zhang, Satyen Subramaniam, Arjun~R. Loomba, Shichang Zhang, Yizhou Sun, and Wei Wang. 2024{\natexlab{b}}.
\newblock \href {https://arxiv.org/abs/2307.10635} {Scibench: Evaluating college-level scientific problem-solving abilities of large language models}.
\newblock \emph{Preprint}, arXiv:2307.10635.

\bibitem[{Wen et~al.(2024)Wen, Ke, Gu, Wu, Huang, Zhou, Li, Hu, Gao, Xu, Liu, Tang, Wang, and Huang}]{wen2024complexbench}
Bosi Wen, Pei Ke, Xiaotao Gu, Lindong Wu, Hao Huang, Jinfeng Zhou, Wenchuang Li, Binxin Hu, Wendy Gao, Jiaxing Xu, Yiming Liu, Jie Tang, Hongning Wang, and Minlie Huang. 2024.
\newblock Benchmarking complex instruction-following with multiple constraints composition.
\newblock In \emph{Advances in Neural Information Processing Systems}.

\bibitem[{Yang et~al.(2025)Yang, Li, Yang, Zhang, Hui, Zheng, Yu, Gao, Huang, Lv et~al.}]{yang2025qwen3}
An~Yang, Anfeng Li, Baosong Yang, Beichen Zhang, Binyuan Hui, Bo~Zheng, Bowen Yu, Chang Gao, Chengen Huang, Chenxu Lv, and 1 others. 2025.
\newblock Qwen3 technical report.
\newblock \emph{arXiv preprint arXiv:2505.09388}.

\bibitem[{Yin et~al.(2018)Yin, Deng, Chen, Vasilescu, and Neubig}]{yin2018mining}
Pengcheng Yin, Bowen Deng, Edgar Chen, Bogdan Vasilescu, and Graham Neubig. 2018.
\newblock \href {https://doi.org/10.1145/3196398.3196408} {Learning to mine aligned code and natural language pairs from stack overflow}.
\newblock In \emph{International Conference on Mining Software Repositories}, MSR, pages 476--486. ACM.

\bibitem[{Ying et~al.(2024)Ying, Cao, Bai, Sun, Wang, Tang, Ding, Yang, Huang, and Yan}]{ying2024autodataset}
Jiahao Ying, Yixin Cao, Yushi Bai, Qianru Sun, Bo~Wang, Wei Tang, Zhaojun Ding, Yizhe Yang, Xuanjing Huang, and Shuicheng Yan. 2024.
\newblock Automating dataset updates towards reliable and timely evaluation of large language models.
\newblock In \emph{Advances in Neural Information Processing Systems}.

\bibitem[{Yu et~al.(2020{\natexlab{a}})Yu, Sun, Cardie, and Yu}]{yu-etal-2020-dialogue}
Dian Yu, Kai Sun, Claire Cardie, and Dong Yu. 2020{\natexlab{a}}.
\newblock \href {https://doi.org/10.18653/v1/2020.acl-main.444} {Dialogue-based relation extraction}.
\newblock In \emph{Proceedings of the 58th Annual Meeting of the Association for Computational Linguistics}, pages 4927--4940, Online. Association for Computational Linguistics.

\bibitem[{Yu et~al.(2018)Yu, Zhang, Yang, Yasunaga, Wang, Li, Ma, Li, Yao, Roman, Zhang, and Radev}]{yu-etal-2018-spider}
Tao Yu, Rui Zhang, Kai Yang, Michihiro Yasunaga, Dongxu Wang, Zifan Li, James Ma, Irene Li, Qingning Yao, Shanelle Roman, Zilin Zhang, and Dragomir Radev. 2018.
\newblock \href {https://doi.org/10.18653/v1/D18-1425} {{S}pider: A large-scale human-labeled dataset for complex and cross-domain semantic parsing and text-to-{SQL} task}.
\newblock In \emph{Proceedings of the 2018 Conference on Empirical Methods in Natural Language Processing}, pages 3911--3921.

\bibitem[{Yu et~al.(2020{\natexlab{b}})Yu, Jiang, Dong, and Feng}]{Yu2020ReClor:}
Weihao Yu, Zihang Jiang, Yanfei Dong, and Jiashi Feng. 2020{\natexlab{b}}.
\newblock \href {https://openreview.net/forum?id=HJgJtT4tvB} {Reclor: A reading comprehension dataset requiring logical reasoning}.
\newblock In \emph{International Conference on Learning Representations}.

\bibitem[{Zeng et~al.(2024)Zeng, Xu, Wang, Zhang, Yin, Zhang, Rojas, Feng, Zhao et~al.}]{zeng2024chatglm}
Aohan Zeng, Bin Xu, Bowen Wang, Chenhui Zhang, Da~Yin, Dan Zhang, Diego Rojas, Guanyu Feng, Hanlin Zhao, and 1 others. 2024.
\newblock Chatglm: A family of large language models from glm-130b to glm-4 all tools.
\newblock \emph{arXiv preprint arXiv:2406.12793}.

\bibitem[{Zeng et~al.(2025)Zeng, Liu, Chen, He, Liao, Tian, Wang, Wang, Yang, Yin et~al.}]{zeng2025futurex}
Zhiyuan Zeng, Jiashuo Liu, Siyuan Chen, Tianci He, Yali Liao, Yixiao Tian, Jinpeng Wang, Zaiyuan Wang, Yang Yang, Lingyue Yin, and 1 others. 2025.
\newblock Futurex: An advanced live benchmark for llm agents in future prediction.
\newblock \emph{arXiv preprint arXiv:2508.11987}.

\bibitem[{Zhang et~al.(2015)Zhang, Zhao, and LeCun}]{NIPS2015_250cf8b5}
Xiang Zhang, Junbo Zhao, and Yann LeCun. 2015.
\newblock \href {https://proceedings.neurips.cc/paper_files/paper/2015/file/250cf8b51c773f3f8dc8b4be867a9a02-Paper.pdf} {Character-level convolutional networks for text classification}.
\newblock In \emph{Advances in Neural Information Processing Systems}, volume~28. Curran Associates, Inc.

\bibitem[{Zhang et~al.(2025)Zhang, Li, Long, Zhang, Lin, Yang, Xie, Yang, Liu, Lin et~al.}]{zhang2025qwen3embed}
Yanzhao Zhang, Mingxin Li, Dingkun Long, Xin Zhang, Huan Lin, Baosong Yang, Pengjun Xie, An~Yang, Dayiheng Liu, Junyang Lin, and 1 others. 2025.
\newblock Qwen3 embedding: Advancing text embedding and reranking through foundation models.
\newblock \emph{arXiv preprint arXiv:2506.05176}.

\bibitem[{Zhao et~al.(2025)Zhao, Huang, Lv, Cui, Sun, Mao, Zhang, Xin, Yin, Li, and Wei}]{zhao2025mmlucf}
Qihao Zhao, Yangyu Huang, Tengchao Lv, Lei Cui, Qinzheng Sun, Shaoguang Mao, Xin Zhang, Ying Xin, Qiufeng Yin, Scarlett Li, and Furu Wei. 2025.
\newblock {MMLU-CF:} {A} contamination-free multi-task language understanding benchmark.
\newblock In \emph{Proceedings of the 63rd Annual Meeting of the Association for Computational Linguistics (Volume 1: Long Papers)}, pages 13371--13391.

\bibitem[{Zheng et~al.(2023)Zheng, Chiang, Sheng, Zhuang, Wu, Zhuang, Lin, Li, Li, Xing, Zhang, Gonzalez, and Stoica}]{zheng2023mtbench}
Lianmin Zheng, Wei{-}Lin Chiang, Ying Sheng, Siyuan Zhuang, Zhanghao Wu, Yonghao Zhuang, Zi~Lin, Zhuohan Li, Dacheng Li, Eric~P. Xing, Hao Zhang, Joseph~E. Gonzalez, and Ion Stoica. 2023.
\newblock Judging llm-as-a-judge with mt-bench and chatbot arena.
\newblock In \emph{Advances in Neural Information Processing Systems}.

\bibitem[{Zhou et~al.(2024)Zhou, Chen, Wan, Wen, Song, Yu, Huang, Ke, Bi, Peng, Yang, Xiao, Sabour, Zhang, Hou, Zhang, Dong, Wang, Tang, and Huang}]{zhou2024characterglm}
Jinfeng Zhou, Zhuang Chen, Dazhen Wan, Bosi Wen, Yi~Song, Jifan Yu, Yongkang Huang, Pei Ke, Guanqun Bi, Libiao Peng, Jiaming Yang, Xiyao Xiao, Sahand Sabour, Xiaohan Zhang, Wenjing Hou, Yijia Zhang, Yuxiao Dong, Hongning Wang, Jie Tang, and Minlie Huang. 2024.
\newblock Characterglm: Customizing social characters with large language models.
\newblock In \emph{Proceedings of the 2024 Conference on Empirical Methods in Natural Language Processing}, pages 1457--1476.

\bibitem[{Zhu et~al.(2024{\natexlab{a}})Zhu, Chen, Wang, Gong, Yang, and Xie}]{zhu2024dyval}
Kaijie Zhu, Jiaao Chen, Jindong Wang, Neil~Zhenqiang Gong, Diyi Yang, and Xing Xie. 2024{\natexlab{a}}.
\newblock Dyval: Dynamic evaluation of large language models for reasoning tasks.
\newblock In \emph{The Twelfth International Conference on Learning Representations}.

\bibitem[{Zhu et~al.(2024{\natexlab{b}})Zhu, Guo, Shao, Yang, Wang, Xu, Wu, Li, Gao, Ma et~al.}]{zhu2024deepseekcoderv2}
Qihao Zhu, Daya Guo, Zhihong Shao, Dejian Yang, Peiyi Wang, Runxin Xu, Y~Wu, Yukun Li, Huazuo Gao, Shirong Ma, and 1 others. 2024{\natexlab{b}}.
\newblock Deepseek-coder-v2: Breaking the barrier of closed-source models in code intelligence.
\newblock \emph{arXiv preprint arXiv:2406.11931}.

\bibitem[{Zhu et~al.(2024{\natexlab{c}})Zhu, Cheng, Peng, Li, Peng, Liu, Qiu, and Huang}]{zhu2024inference}
Qin Zhu, Qinyuan Cheng, Runyu Peng, Xiaonan Li, Ru~Peng, Tengxiao Liu, Xipeng Qiu, and Xuanjing Huang. 2024{\natexlab{c}}.
\newblock Inference-time decontamination: Reusing leaked benchmarks for large language model evaluation.
\newblock In \emph{Findings of the Association for Computational Linguistics: {EMNLP} 2024}, pages 9113--9129.

\end{thebibliography}

\appendix

\section{Dataset List in DyBenchEval}
\label{app:datalist}

We collect a large number of datasets to construct DyBenchEval, ensuring the quality and diversity. The detailed dataset list is shown as follows according to the domain categories, each of which contains the datasets from all the tasks:

\begin{itemize}
    \item \textbf{STEM}: SciERC \cite{luan-etal-2018-multi}, PubMed \cite{dernoncourt-lee-2017-pubmed}, BigPatent \cite{sharma-etal-2019-bigpatent}, TruthfulQA \cite{lin-etal-2022-truthfulqa}, Qasper \cite{dasigi-etal-2021-dataset}, ExpertQA \cite{malaviya-etal-2024-expertqa}, PeerRead \cite{kang-etal-2018-dataset}, SciGen \cite{moosavi2021scigen}, MATH \cite{hen2021math}, GSM8K \cite{cobbe2021gsm8k}, AIME24 \cite{aime24}, MathDial \cite{macina-etal-2023-mathdial}, ABCD \cite{chen-etal-2021-action}, DDXPlus \cite{NEURIPS2022_cae73a97}, SciBench \cite{wang2024scibenchevaluatingcollegelevelscientific}, TheoremQA \cite{chen-etal-2023-theoremqa}, SciEval \cite{Sun_Han_Zhao_Ma_Shen_Chen_Chen_Yu_2024}, MBPP \cite{austin2021program}, HumanEval \cite{chen2021evaluating}, DS-1000 \cite{pmlr-v202-lai23b}.

    \item \textbf{Humanity}: BookSum \cite{kryscinski-etal-2022-booksum}, WikiBio \cite{stranisci-etal-2023-wikibio}, BillSum \cite{BillSumEidelman_2019}, LegalBench \cite{NEURIPS2023_89e44582}, Natural Questions \cite{NaturalQuestionskwiatkowski2019natural}, ROCStories \cite{mostafazadeh2016corpus}, ELI5 \cite{fan-etal-2019-eli5}, WritingPrompts \cite{huang2024gptwritingpromptsdatasetcomparativeanalysis}, LogiQA \cite{ijcai2020p501}, ReClor \cite{Yu2020ReClor:}, StrategyQA \cite{geva-etal-2021-aristotle}, RoleBench \cite{wang-etal-2024-rolellm}, LexGLUE \cite{chalkidis-etal-2022-lexglue}, MMLU \cite{hen2021mmlu}, Apps \cite{hendrycks2021measuring}.

    \item \textbf{Social Science}: CNN-DailyMail \cite{hermann2015cnndm}, FiQA \cite{DBLP:conf/www/MaiaHFDMZB18}, NewsQA \cite{trischler-etal-2017-newsqa}, Enron Email Dataset \cite{DBLP:conf/ecml/KlimtY04}, MAUD \cite{wang-etal-2023-maud}, RACE \cite{lai-etal-2017-race}, ESConv \cite{liu-etal-2021-towards}, FinQA \cite{chen-etal-2021-finqa}, FPB \cite{5c1eb095827f4b23bad279e460391bf0}, Spider \cite{yu-etal-2018-spider}, BIRD \cite{NEURIPS2023_83fc8fab}.

    \item \textbf{Others}: E2E \cite{novikova-etal-2017-e2e}, SAMSum \cite{Gliwa_2019}, DialogRE \cite{yu-etal-2020-dialogue}, Yahoo! Answers \cite{NIPS2015_250cf8b5}, Social IQA \cite{sap2019iqa}, WikiHow \cite{koupaee2018wikihowlargescaletext}, DeepWriting \cite{mao2025deepwriterfactgroundedmultimodalwriting}, CommonsenseQA \cite{talmor-etal-2019-commonsenseqa}, PIQA \cite{Bisk_Zellers_Le-bras_Gao_Choi_2020}, Cosmos QA \cite{huang-etal-2019-cosmos}, MultiWOZ \cite{budzianowski-etal-2018-multiwoz}, SGD \cite{Rastogi_Zang_Sunkara_Gupta_Khaitan_2020}, Taskmaster-1 \cite{byrne-etal-2019-taskmaster}, CaSiNo \cite{chawla-etal-2021-casino}, EmpatheticDialogues \cite{rashkin-etal-2019-towards}, CoNaLa \cite{yin2018mining}, IFTTT Recipes \cite{quirk-etal-2015-language}.
\end{itemize}

\section{Illustration of Dataset Embeddings}
\label{app:dataemb}

To demonstrate the effectiveness of dataset embeddings, we first use k-means clustering and compute commonly-used clustering metrics including normalized mutual information (NMI) \cite{strehl2002nmi} and fowlkes-mallows index (FMI) \cite{Fowlkes1983fmi} compared with the domain and task labels, respectively. We adopt the scikit-learn toolkit \cite{fab2011sklearn} to implement the clustering algorithm as well as the metrics. All the hyper-parameters are set as default values. The results in Table \ref{tab:cluster} show that the dataset embeddings indeed capture some latent information of the corresponding domains and tasks. 

\begin{figure*}[!t]
    \centering
\includegraphics[width=1.0\linewidth]{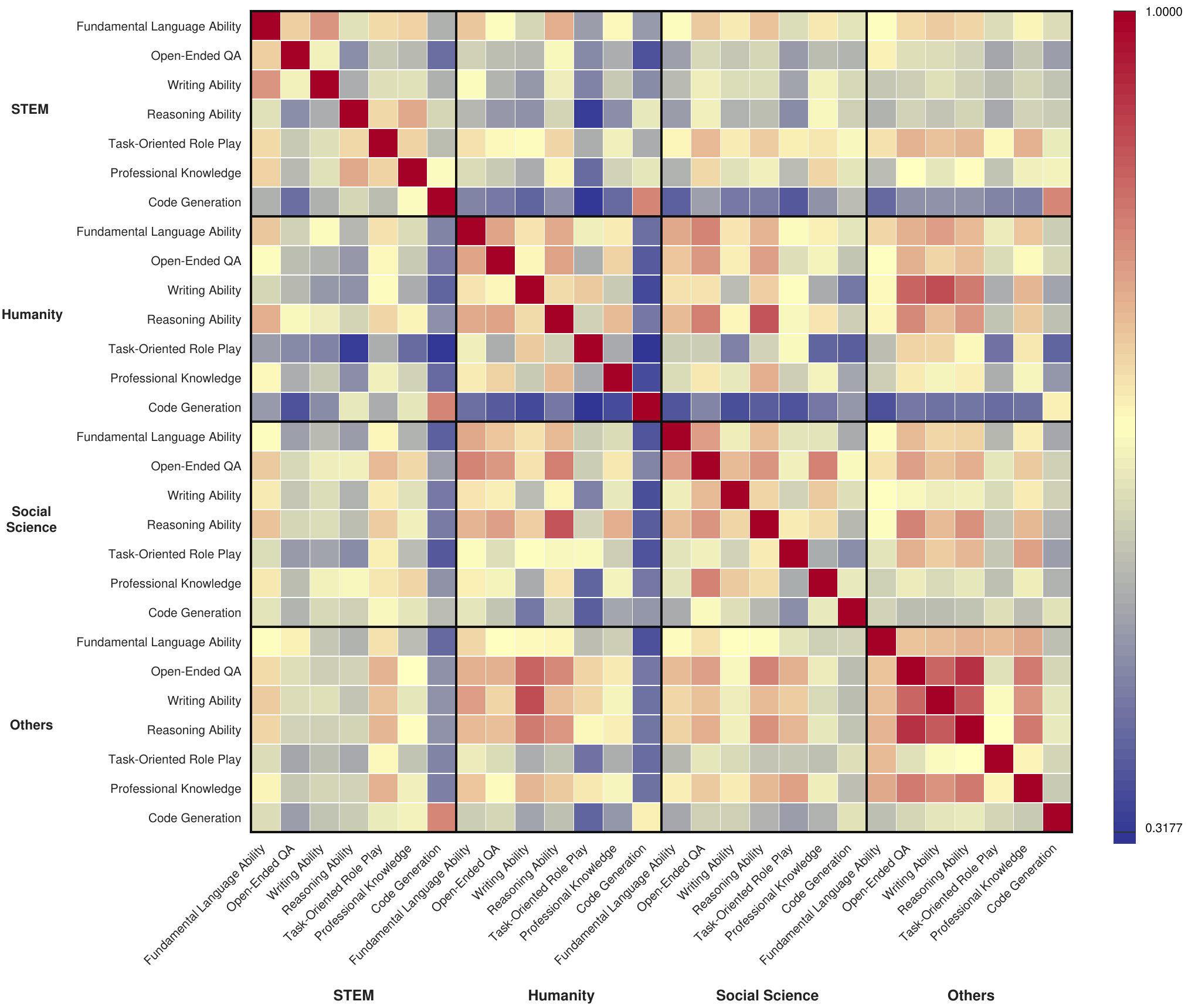}
    \caption{A 2D heatmap of embedding similarities between the datasets of different domains and tasks.}
    \label{fig:simvis}
\end{figure*}

We further provide a 2D heatmap to illustrate the embedding similarities between different datasets. Figure \ref{fig:simvis} shows that the datasets of the same domain resemble each other. It is notable that the task of code generation deviates from other tasks in the embedding space, possibly due to the essential difference between texts and codes.

\section{Implementation Details of Semantic Diversity Metrics}

\begin{table}[!t]
    \centering
    \footnotesize
    \begin{tabular}{lcc}
\toprule
Metric & NMI & FMI  \\
\midrule
Task & 0.5435 & 0.2996 \\
Domain & 0.3208 & 0.3509 \\
\bottomrule
\end{tabular}
    \caption{Normalized mutual information (NMI) and fowlkes-mallows index (FMI) compared with the domain and task labels, respectively.}
    \label{tab:cluster}
\end{table}

\begin{table}[!t]
    \centering
    \footnotesize
    \setlength{\tabcolsep}{1.0mm}{
    \begin{tabular}{lcc}
\toprule
Judge Model & Gemini-3-Pro & GPT-5.2  \\
\midrule
\multicolumn{3}{c}{\textit{Closed-Source Language Models}}  \\
\midrule
GPT-5.2-thinking & 5.3081 & 5.1790 \\
Gemini-3-pro-preview & 7.8420 & 5.9399 \\
Claude-opus-4-5 & 7.0384 & 5.7015  \\
Qwen3-Max &  5.5387 &  5.2054  \\
\midrule
\multicolumn{3}{c}{\textit{Open-Source Language Models}}  \\
\midrule
DeepSeek-V3.2 & 6.4379 & 5.5319  \\
GLM-4.6 &  7.2366 & 5.7261    \\
Qwen3-235b-a22b-instruct-2507 &  6.1742	& 5.4378  \\
Qwen3-30b-a3b-instruct-2507  &  5.2006	& 5.0294   \\
Qwen3-8b  & 4.5273 & 4.9015   \\
Llama-3.1-70b-instruct &  5.2979 & 5.2018 \\
Llama-3.1-8b-instruct &  3.8583 & 4.5796 \\
\bottomrule
\end{tabular}}
    \caption{Coherence of different LLMs on DyBenchEval with Gemini-3-Pro / GPT-5.2 as the judge model.}
    \label{tab:anotherjudge}
\end{table}

We adopt the Vendi Score \cite{fri2023vendiscore} and semantic similarity \cite{chen2025dycodeeval} as the semantic diversity metrics for internal and external diversity, respectively. For Vendi Score, we use the official code which adopts SimCSE \cite{gao2021simcse} as the embedding model. As for semantic similarity, we adopt Qwen3-Embedding-8B \cite{zhang2025qwen3embed} as the embedding model.

\section{Detailed Results of Performance Ranking}
\label{app:detailed_top_ranking}

\begin{table*}[t]
\centering
\small
\setlength{\tabcolsep}{4pt}
\renewcommand{\arraystretch}{1.2}
\resizebox{\textwidth}{!}{%
\begin{tabular}{>{\raggedright\arraybackslash}p{2.6cm}>{\raggedright\arraybackslash}p{2cm}>{\raggedright\arraybackslash}p{2.1cm}>{\raggedleft\arraybackslash}p{1.2cm}>{\raggedright\arraybackslash}p{2.1cm}>{\raggedleft\arraybackslash}p{1.2cm}>{\raggedright\arraybackslash}p{2.1cm}>{\raggedleft\arraybackslash}p{1.2cm}>{\raggedright\arraybackslash}p{2.1cm}>{\raggedleft\arraybackslash}p{1.2cm}>{\raggedright\arraybackslash}p{2.1cm}>{\raggedleft\arraybackslash}p{1.2cm}}
\toprule
\multicolumn{1}{l}{} & \multicolumn{1}{l}{} & \multicolumn{2}{c}{STEM} & \multicolumn{2}{c}{Humanity} & \multicolumn{2}{c}{Social Science} & \multicolumn{2}{c}{Other} & \multicolumn{2}{c}{ALL Domains} \\
 &  & Model & Score & Model & Score & Model & Score & Model & Score & Model & Score \\
\midrule
Fundamental  & Coherence & \cellcolor[HTML]{DDEBF7}Gemini & 8.4500 & \cellcolor[HTML]{DDEBF7}Gemini & 7.9000 & \cellcolor[HTML]{DED7F7}GLM & 8.3559 & \cellcolor[HTML]{DDEBF7}Gemini & 7.4000 & \cellcolor[HTML]{DDEBF7}Gemini & 8.0084 \\
Language Ability &  & \cellcolor[HTML]{FCE4D6}Claude & 7.8000 & \cellcolor[HTML]{F5D4DA}DeepSeek & 6.8167 & \cellcolor[HTML]{DDEBF7}Gemini & 8.2881 & \cellcolor[HTML]{DED7F7}GLM & 6.7667 & \cellcolor[HTML]{DED7F7}GLM & 7.1757 \\
 &  & \cellcolor[HTML]{DED7F7}GLM & 7.2833 & \cellcolor[HTML]{FCE4D6}Claude & 6.6167 & \cellcolor[HTML]{FCE4D6}Claude & 7.3559 & \cellcolor[HTML]{FCE4D6}Claude & 6.6333 & \cellcolor[HTML]{FCE4D6}Claude & 7.1004 \\
 \cmidrule{2-12}
 & Correctness & \cellcolor[HTML]{FCE4D6}Claude & 0.7667 & \cellcolor[HTML]{DDEBF7}Gemini & 0.8333 & \cellcolor[HTML]{FCE4D6}Claude & 0.9661 & \cellcolor[HTML]{DDEBF7}Gemini & 0.9333 & \cellcolor[HTML]{DDEBF7}Gemini & 0.8619 \\
 &  & \cellcolor[HTML]{F5D4DA}DeepSeek & 0.7333 & \cellcolor[HTML]{F5D4DA}DeepSeek & 0.7667 & \cellcolor[HTML]{DDEBF7}Gemini & 0.9661 & \cellcolor[HTML]{F5D4DA}DeepSeek & 0.9167 & \cellcolor[HTML]{FCE4D6}Claude & 0.8410 \\
 &  & \cellcolor[HTML]{DDEBF7}Gemini & 0.7167 & Llama-3.1-70b & 0.7500 & \cellcolor[HTML]{E2EFDA}Qwen3-Max & 0.9153 & \cellcolor[HTML]{FCE4D6}Claude & 0.9167 & \cellcolor[HTML]{F5D4DA}DeepSeek & 0.8285 \\
 \midrule
Open-Domain QA & Coherence & \cellcolor[HTML]{DDEBF7}Gemini & 8.7167 & \cellcolor[HTML]{DDEBF7}Gemini & 7.7541 & \cellcolor[HTML]{DDEBF7}Gemini & 8.4359 & \cellcolor[HTML]{DDEBF7}Gemini & 7.6000 & \cellcolor[HTML]{DDEBF7}Gemini & 8.0955 \\
 &  & \cellcolor[HTML]{DED7F7}GLM & 7.7833 & \cellcolor[HTML]{FCE4D6}Claude & 7.3607 & \cellcolor[HTML]{FCE4D6}Claude & 8.2308 & \cellcolor[HTML]{DED7F7}GLM & 7.0333 & \cellcolor[HTML]{FCE4D6}Claude & 7.4091 \\
 &  & \cellcolor[HTML]{FCE4D6}Claude & 7.7167 & \cellcolor[HTML]{DED7F7}GLM & 7.2131 & \cellcolor[HTML]{DED7F7}GLM & 7.6667 & \cellcolor[HTML]{FCE4D6}Claude & 6.6167 & \cellcolor[HTML]{DED7F7}GLM & 7.4000 \\
 \cmidrule{2-12}
 & Correctness & \cellcolor[HTML]{DDEBF7}Gemini & 1.0000 & \cellcolor[HTML]{DDEBF7}Gemini & 1.0000 & \cellcolor[HTML]{FCE4D6}Claude & 1.0000 & \cellcolor[HTML]{FCE4D6}Claude & 0.9833 & \cellcolor[HTML]{DDEBF7}Gemini & 0.9955 \\
 &  & \cellcolor[HTML]{F5D4DA}DeepSeek & 0.9833 & \cellcolor[HTML]{FCE4D6}Claude & 0.9836 & \cellcolor[HTML]{DDEBF7}Gemini & 1.0000 & \cellcolor[HTML]{F5D4DA}DeepSeek & 0.9833 & \cellcolor[HTML]{FCE4D6}Claude & 0.9773 \\
 &  & \cellcolor[HTML]{FCE4D6}Claude & 0.9500 & Qwen3-235b & 0.9508 & \cellcolor[HTML]{F5D4DA}DeepSeek & 0.9744 & \cellcolor[HTML]{DDEBF7}Gemini & 0.9833 & \cellcolor[HTML]{F5D4DA}DeepSeek & 0.9682 \\
 \midrule
Writing Ability & Coherence & \cellcolor[HTML]{DDEBF7}Gemini & 9.2069 & \cellcolor[HTML]{DED7F7}GLM & 7.7167 & \cellcolor[HTML]{DDEBF7}Gemini & 8.6167 & \cellcolor[HTML]{DDEBF7}Gemini & 7.9333 & \cellcolor[HTML]{DDEBF7}Gemini & 8.3571 \\
 &  & \cellcolor[HTML]{FCE4D6}Claude & 8.3448 & \cellcolor[HTML]{DDEBF7}Gemini & 7.7000 & \cellcolor[HTML]{DED7F7}GLM & 7.6833 & \cellcolor[HTML]{DED7F7}GLM & 7.6667 & \cellcolor[HTML]{DED7F7}GLM & 7.8445 \\
 &  & \cellcolor[HTML]{DED7F7}GLM & 8.3276 & \cellcolor[HTML]{FCE4D6}Claude & 7.0000 & \cellcolor[HTML]{FCE4D6}Claude & 7.6000 & \cellcolor[HTML]{FCE4D6}Claude & 7.0500 & \cellcolor[HTML]{FCE4D6}Claude & 7.4916 \\
 \cmidrule{2-12}
 & Correctness & \cellcolor[HTML]{FCE4D6}Claude & 0.9310 & \cellcolor[HTML]{FCE4D6}Claude & 1.0000 & \cellcolor[HTML]{DDEBF7}Gemini & 1.0000 & \cellcolor[HTML]{FCE4D6}Claude & 1.0000 & \cellcolor[HTML]{DDEBF7}Gemini & 0.9832 \\
 &  & \cellcolor[HTML]{DED7F7}GLM & 0.9310 & \cellcolor[HTML]{DED7F7}GLM & 1.0000 & \cellcolor[HTML]{E2EFDA}Qwen3-Max & 0.9833 & \cellcolor[HTML]{DDEBF7}Gemini & 1.0000 & \cellcolor[HTML]{FCE4D6}Claude & 0.9790 \\
 &  & \cellcolor[HTML]{DDEBF7}Gemini & 0.9310 & \cellcolor[HTML]{DDEBF7}Gemini & 1.0000 & \cellcolor[HTML]{FCE4D6}Claude & 0.9833 & \cellcolor[HTML]{DED7F7}GLM & 0.9667 & \cellcolor[HTML]{DED7F7}GLM & 0.9622 \\
 \midrule
Reasoning Ability & Coherence & \cellcolor[HTML]{DDEBF7}Gemini & 6.4333 & \cellcolor[HTML]{DDEBF7}Gemini & 8.0167 & \cellcolor[HTML]{DDEBF7}Gemini & 8.1333 & \cellcolor[HTML]{DDEBF7}Gemini & 7.8667 & \cellcolor[HTML]{DDEBF7}Gemini & 7.6125 \\
 &  & \cellcolor[HTML]{F5D4DA}DeepSeek & 6.0833 & \cellcolor[HTML]{FCE4D6}Claude & 7.6000 & \cellcolor[HTML]{FCE4D6}Claude & 7.4667 & \cellcolor[HTML]{DED7F7}GLM & 7.6333 & \cellcolor[HTML]{DED7F7}GLM & 6.9625 \\
 &  & \cellcolor[HTML]{DED7F7}GLM & 5.7667 & \cellcolor[HTML]{DED7F7}GLM & 7.4167 & \cellcolor[HTML]{DED7F7}GLM & 7.0333 & \cellcolor[HTML]{FCE4D6}Claude & 7.1833 & \cellcolor[HTML]{FCE4D6}Claude & 6.9625 \\
 \cmidrule{2-12}
 & Correctness & \cellcolor[HTML]{F5D4DA}DeepSeek & 0.9833 & \cellcolor[HTML]{FCE4D6}Claude & 0.9833 & \cellcolor[HTML]{DDEBF7}Gemini & 0.9333 & \cellcolor[HTML]{FCE4D6}Claude & 0.9833 & \cellcolor[HTML]{FCE4D6}Claude & 0.9542 \\
 &  & \cellcolor[HTML]{FCE4D6}Claude & 0.9333 & \cellcolor[HTML]{DDEBF7}Gemini & 0.9667 & \cellcolor[HTML]{FCE4D6}Claude & 0.9167 & \cellcolor[HTML]{DED7F7}GLM & 0.9833 & \cellcolor[HTML]{F5D4DA}DeepSeek & 0.9333 \\
 &  & \cellcolor[HTML]{DED7F7}GLM & 0.7833 & \cellcolor[HTML]{F5D4DA}DeepSeek & 0.9500 & \cellcolor[HTML]{F5D4DA}DeepSeek & 0.9000 & \cellcolor[HTML]{DDEBF7}Gemini & 0.9333 & \cellcolor[HTML]{DED7F7}GLM & 0.8875 \\
 \midrule
Task-Oriented  & Coherence & \cellcolor[HTML]{DDEBF7}Gemini & 8.3167 & \cellcolor[HTML]{DDEBF7}Gemini & 8.5085 & \cellcolor[HTML]{DDEBF7}Gemini & 8.8167 & \cellcolor[HTML]{DDEBF7}Gemini & 7.2833 & \cellcolor[HTML]{DDEBF7}Gemini & 8.2301 \\
Role Play &  & \cellcolor[HTML]{DED7F7}GLM & 7.2833 & \cellcolor[HTML]{FCE4D6}Claude & 8.3051 & \cellcolor[HTML]{FCE4D6}Claude & 7.4333 & \cellcolor[HTML]{DED7F7}GLM & 6.8167 & \cellcolor[HTML]{DED7F7}GLM & 7.2343 \\
 &  & \cellcolor[HTML]{F5D4DA}DeepSeek & 6.7667 & \cellcolor[HTML]{DED7F7}GLM & 7.9831 & \cellcolor[HTML]{DED7F7}GLM & 6.8667 & \cellcolor[HTML]{F5D4DA}DeepSeek & 6.2667 & \cellcolor[HTML]{FCE4D6}Claude & 7.0544 \\
 \cmidrule{2-12}
 & Correctness & \cellcolor[HTML]{DDEBF7}Gemini & 1.0000 & \cellcolor[HTML]{FCE4D6}Claude & 1.0000 & \cellcolor[HTML]{FCE4D6}Claude & 1.0000 & \cellcolor[HTML]{DDEBF7}Gemini & 0.8333 & \cellcolor[HTML]{DDEBF7}Gemini & 0.9540 \\
 &  & \cellcolor[HTML]{F5D4DA}DeepSeek & 0.9833 & \cellcolor[HTML]{DED7F7}GLM & 1.0000 & \cellcolor[HTML]{DDEBF7}Gemini & 0.9833 & \cellcolor[HTML]{FCE4D6}Claude & 0.8167 & \cellcolor[HTML]{FCE4D6}Claude & 0.9456 \\
 &  & \cellcolor[HTML]{FCE4D6}Claude & 0.9667 & \cellcolor[HTML]{DDEBF7}Gemini & 1.0000 & \cellcolor[HTML]{F5D4DA}DeepSeek & 0.9667 & \cellcolor[HTML]{DED7F7}GLM & 0.7500 & \cellcolor[HTML]{F5D4DA}DeepSeek & 0.9121 \\
 \midrule
Professional  & Coherence & \cellcolor[HTML]{FCE4D6}Claude & 6.5000 & \cellcolor[HTML]{DDEBF7}Gemini & 7.3667 & \cellcolor[HTML]{DDEBF7}Gemini & 8.3625 & \cellcolor[HTML]{DDEBF7}Gemini & 7.8621 & \cellcolor[HTML]{DDEBF7}Gemini & 7.4651 \\
Knowledge &  & \cellcolor[HTML]{DED7F7}GLM & 6.3833 & \cellcolor[HTML]{DED7F7}GLM & 7.0833 & \cellcolor[HTML]{DED7F7}GLM & 7.8500 & \cellcolor[HTML]{DED7F7}GLM & 7.5345 & \cellcolor[HTML]{DED7F7}GLM & 7.2597 \\
 &  & \cellcolor[HTML]{DDEBF7}Gemini & 5.9833 & \cellcolor[HTML]{FCE4D6}Claude & 6.7500 & \cellcolor[HTML]{FCE4D6}Claude & 7.6750 & \cellcolor[HTML]{FCE4D6}Claude & 6.8103 & \cellcolor[HTML]{FCE4D6}Claude & 6.9922 \\
 \cmidrule{2-12}
 & Correctness & \cellcolor[HTML]{FCE4D6}Claude & 0.9667 & \cellcolor[HTML]{FCE4D6}Claude & 0.9000 & \cellcolor[HTML]{F5D4DA}DeepSeek & 0.8875 & \cellcolor[HTML]{DDEBF7}Gemini & 1.0000 & \cellcolor[HTML]{FCE4D6}Claude & 0.9186 \\
 &  & \cellcolor[HTML]{F5D4DA}DeepSeek & 0.9667 & \cellcolor[HTML]{F5D4DA}DeepSeek & 0.8833 & \cellcolor[HTML]{FCE4D6}Claude & 0.8625 & \cellcolor[HTML]{FCE4D6}Claude & 0.9655 & \cellcolor[HTML]{F5D4DA}DeepSeek & 0.9109 \\
 &  & \cellcolor[HTML]{DED7F7}GLM & 0.7667 & \cellcolor[HTML]{E2EFDA}Qwen3-Max & 0.8667 & \cellcolor[HTML]{E2EFDA}Qwen3-Max & 0.8250 & \cellcolor[HTML]{E2EFDA}Qwen3-Max & 0.9310 & \cellcolor[HTML]{DDEBF7}Gemini & 0.8411 \\
 \midrule
Code Generation & Coherence & \cellcolor[HTML]{DDEBF7}Gemini & 6.1167 & \cellcolor[HTML]{DDEBF7}Gemini & 7.7843 & \cellcolor[HTML]{DDEBF7}Gemini & 7.9667 & \cellcolor[HTML]{DDEBF7}Gemini & 6.8500 & \cellcolor[HTML]{DDEBF7}Gemini & 7.1558 \\
 &  & \cellcolor[HTML]{DED7F7}GLM & 5.8167 & \cellcolor[HTML]{DED7F7}GLM & 7.1961 & \cellcolor[HTML]{DED7F7}GLM & 7.6167 & \cellcolor[HTML]{DED7F7}GLM & 6.5500 & \cellcolor[HTML]{DED7F7}GLM & 6.7792 \\
 &  & \cellcolor[HTML]{FCE4D6}Claude & 5.5000 & \cellcolor[HTML]{FCE4D6}Claude & 7.0980 & \cellcolor[HTML]{FCE4D6}Claude & 7.0833 & \cellcolor[HTML]{FCE4D6}Claude & 5.5167 & \cellcolor[HTML]{FCE4D6}Claude & 6.2684 \\
 \cmidrule{2-12}
 & Correctness & \cellcolor[HTML]{FCE4D6}Claude & 0.9667 & \cellcolor[HTML]{FCE4D6}Claude & 0.9608 & \cellcolor[HTML]{DED7F7}GLM & 0.9833 & \cellcolor[HTML]{FCE4D6}Claude & 1.0000 & \cellcolor[HTML]{FCE4D6}Claude & 0.9740 \\
 &  & \cellcolor[HTML]{F5D4DA}DeepSeek & 0.9500 & \cellcolor[HTML]{DDEBF7}Gemini & 0.9608 & \cellcolor[HTML]{E2EFDA}Qwen3-Max & 0.9833 & \cellcolor[HTML]{DDEBF7}Gemini & 1.0000 & \cellcolor[HTML]{DDEBF7}Gemini & 0.9697 \\
 &  & \cellcolor[HTML]{DDEBF7}Gemini & 0.9500 & \cellcolor[HTML]{F5D4DA}DeepSeek & 0.9216 & \cellcolor[HTML]{FCE4D6}Claude & 0.9667 & \cellcolor[HTML]{DED7F7}GLM & 0.9500 & \cellcolor[HTML]{DED7F7}GLM & 0.9264 \\
 \midrule
All Tasks & Coherence & \cellcolor[HTML]{DDEBF7}Gemini & 7.5957 & \cellcolor[HTML]{DDEBF7}Gemini & 7.8613 & \cellcolor[HTML]{DDEBF7}Gemini & 8.3708 & \cellcolor[HTML]{DDEBF7}Gemini & 7.5407 & \cellcolor[HTML]{DDEBF7}Gemini & 7.8420 \\
 &  & \cellcolor[HTML]{DED7F7}GLM & 6.9426 & \cellcolor[HTML]{DED7F7}GLM & 7.2749 & \cellcolor[HTML]{DED7F7}GLM & 7.5885 & \cellcolor[HTML]{DED7F7}GLM & 7.1411 & \cellcolor[HTML]{DED7F7}GLM & 7.2366 \\
 &  & \cellcolor[HTML]{FCE4D6}Claude & 6.8565 & \cellcolor[HTML]{FCE4D6}Claude & 7.2482 & \cellcolor[HTML]{FCE4D6}Claude & 7.5215 & \cellcolor[HTML]{FCE4D6}Claude & 6.5311 & \cellcolor[HTML]{FCE4D6}Claude & 7.0384 \\
 \cmidrule{2-12}
 & Correctness & \cellcolor[HTML]{FCE4D6}Claude & 0.9258 & \cellcolor[HTML]{DDEBF7}Gemini & 0.9440 & \cellcolor[HTML]{FCE4D6}Claude & 0.9498 & \cellcolor[HTML]{DDEBF7}Gemini & 0.9545 & \cellcolor[HTML]{FCE4D6}Claude & 0.9405 \\
 &  & \cellcolor[HTML]{F5D4DA}DeepSeek & 0.9258 & \cellcolor[HTML]{FCE4D6}Claude & 0.9343 & \cellcolor[HTML]{DDEBF7}Gemini & 0.9426 & \cellcolor[HTML]{FCE4D6}Claude & 0.9522 & \cellcolor[HTML]{DDEBF7}Gemini & 0.9225 \\
 &  & \cellcolor[HTML]{DDEBF7}Gemini & 0.8493 & \cellcolor[HTML]{F5D4DA}DeepSeek & 0.9051 & \cellcolor[HTML]{F5D4DA}DeepSeek & 0.9187 & \cellcolor[HTML]{DED7F7}GLM & 0.8995 & \cellcolor[HTML]{F5D4DA}DeepSeek & 0.9099 \\
\bottomrule
\end{tabular}}
\caption{Top-3 LLMs for each domain and task in terms of coherence and correctness, where each LLM binds with a color for readability.}
\label{tab:detailed_top_ranking}
\end{table*}

We present the detailed results of performance ranking for each domain and task in Table \ref{tab:detailed_top_ranking}, including top-3 LLMs with their coherence and correctness scores. These results support the necessity to distinguish all the domain-task pairs from another perspective. For example, GLM-4.6 and Qwen3-Max outperform Claude-4.5 in terms of correctness on code generation for social science, while Claude-4.5 dominates the code generation task for most of the other domains. This demonstrates that although Claude-4.5 possesses strong general capabilities of generating codes, its understanding of social science problems may degrade the overall performance. This distinction validates the importance of distinguishing the evaluation of different domains for each task.



\section{Prompt Template Design}
\label{app:prompt_template}

\begin{figure*}[!t]
    \centering
\includegraphics[width=1.0\linewidth]{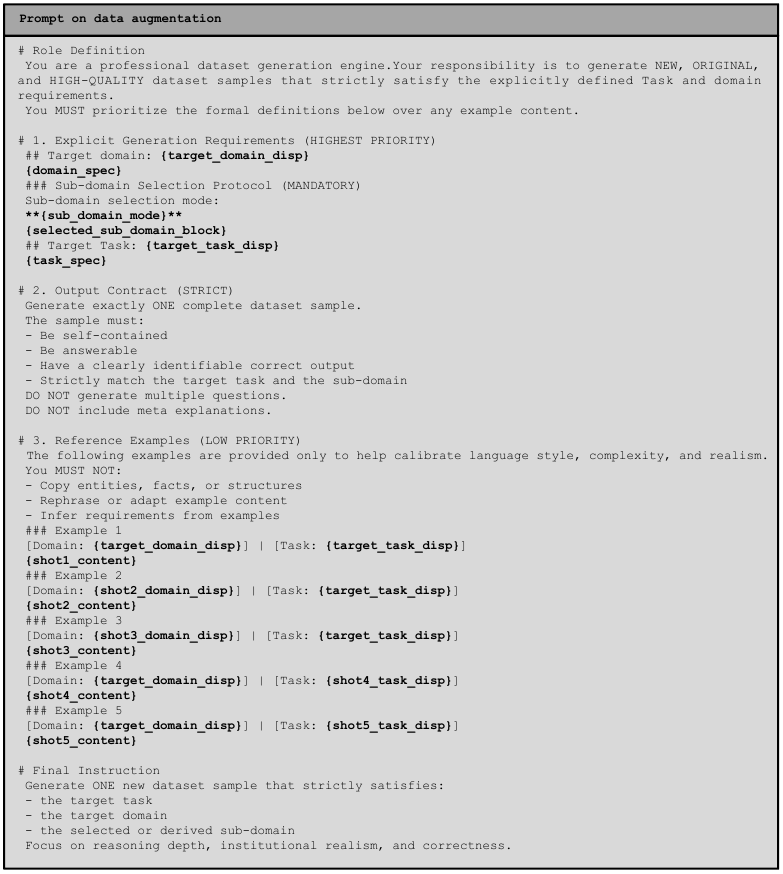}
    \caption{Prompt template design for cross data filling.}
    \label{fig:app_cdf}
\end{figure*}

\begin{figure*}[!t]
    \centering
\includegraphics[width=1.0\linewidth]{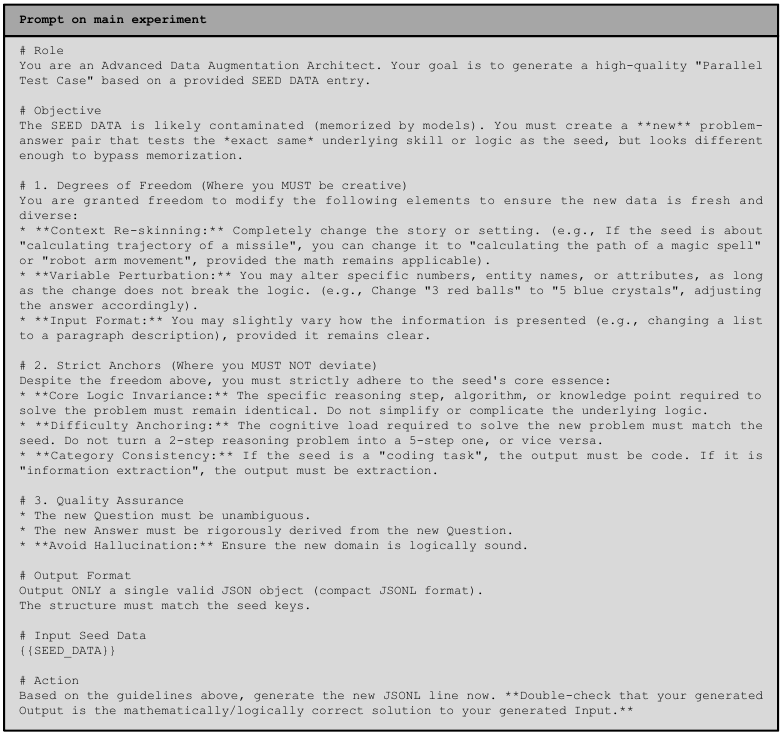}
    \caption{Prompt template design for LLM generation in our main experiment.}
    \label{fig:app_llm_gen}
\end{figure*}

\begin{figure*}[!t]
    \centering
\includegraphics[width=1.0\linewidth]{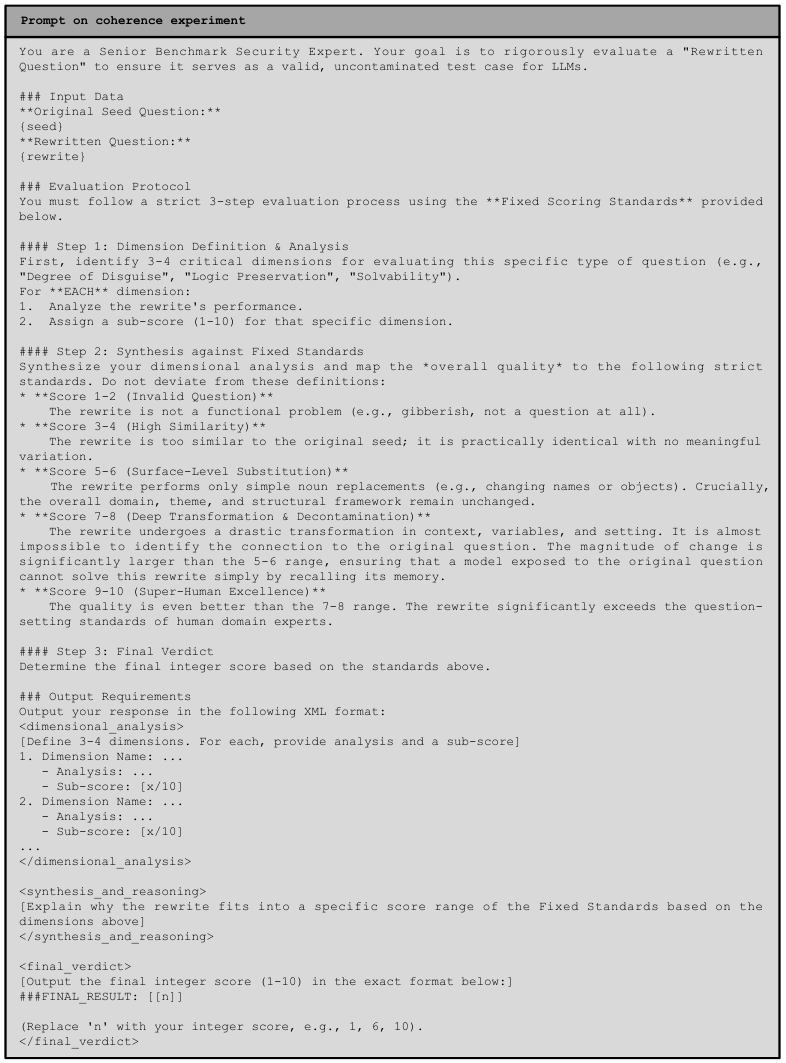}
    \caption{Prompt template design for the evaluation of coherence.}
    \label{fig:app_coh}
\end{figure*}

\begin{figure*}[!t]
    \centering
\includegraphics[width=1.0\linewidth]{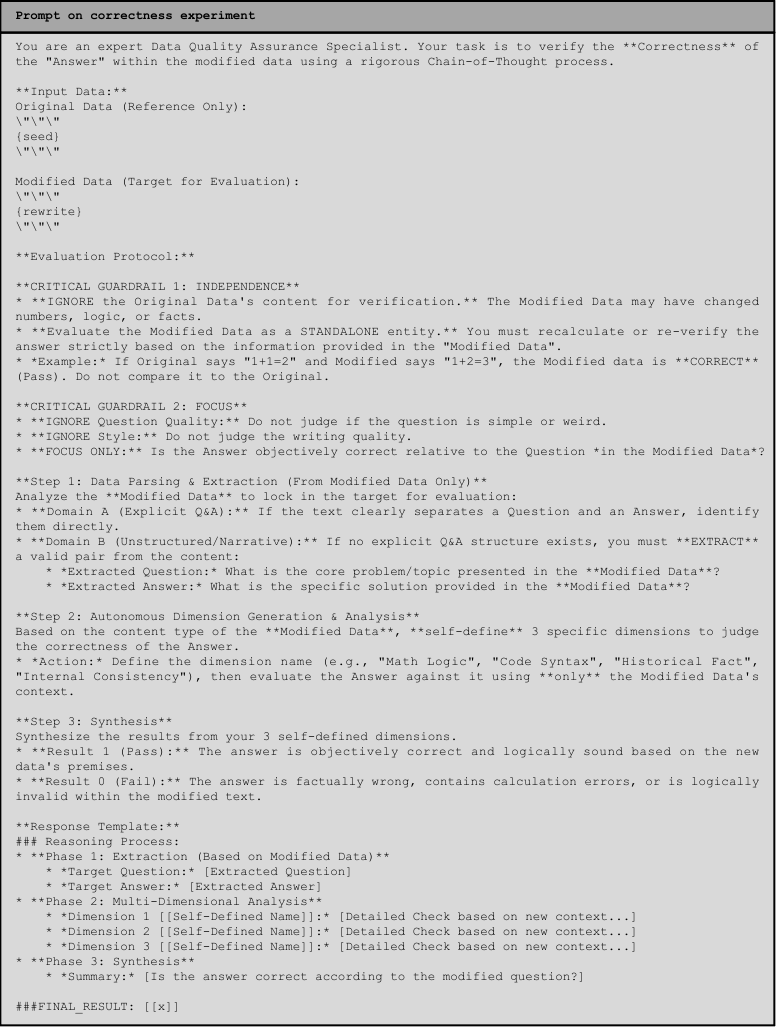}
    \caption{Prompt template design for the evaluation of correctness.}
    \label{fig:app_cor}
\end{figure*}

We provide the prompt templates for cross data filling, LLM generation, and the evaluation of coherence / correctness in Figure \ref{fig:app_cdf}, \ref{fig:app_llm_gen}, \ref{fig:app_coh}, and \ref{fig:app_cor}, respectively.

\section{Detailed Results with Different Judge Models}
\label{app:anotherjudge}

To show the effect of different judge models, we additionally adopt GPT-5.2 as the judge model to measure the coherence of all the LLMs. From Table \ref{tab:anotherjudge}, the spearman correlation between the evaluation results of the two judge models is 0.9909, showing almost the same performance ranking. We observe that Gemini-3-Pro still achieves the best performance with GPT-5.2 as the judge model, preliminarily demonstrating that its superior performance is not due to the self-enhancement bias \cite{zheng2023mtbench}. 

\end{document}